\documentclass{article}

\usepackage[main,final]{neurips_2026}

\usepackage[utf8]{inputenc}
\usepackage[T1]{fontenc}
\usepackage{hyperref}
\usepackage{url}
\usepackage{booktabs}
\usepackage{amsfonts}
\usepackage{amsmath}
\usepackage{amssymb}
\usepackage{amsthm}
\usepackage{nicefrac}
\usepackage{microtype}
\usepackage{xcolor}
\usepackage{graphicx}
\usepackage{bm}

\usepackage{tikz}
\usepackage{float}
\usepackage{caption}
\usepackage{wrapfig}
\usepackage{needspace}

\newcommand{\Lcal}{\mathcal{L}}
\newcommand{\Rcal}{\mathcal{R}}

\newcommand{\X}{\mathbf{X}}
\newcommand{\y}{\mathbf{y}}
\newcommand{\I}{\mathbf{I}}
\newcommand{\E}{\mathbb{E}}

\newcommand{\added}[1]{#1}
\newcommand{\addedcite}[1]{\citep{#1}}
\newcommand{\datasetcite}[1]{\addedcite{#1}}

\newcommand{\Rhat}{\hat{\mathcal{R}}}
\newcommand{\w}{\bm{\omega}}
\newcommand{\wstar}{\bm{\omega}^*}
\newcommand{\x}{\mathbf{x}}

\newcommand{\Hmat}{\mathbf{H}}
\newcommand{\expit}{\psi}

\newtheorem{theorem}{Theorem}
\newtheorem{corollary}[theorem]{Corollary}
\newtheorem{proposition}[theorem]{Proposition}
\newtheorem{definition}[theorem]{Definition}

\title{What the Geometry of Good Models Tells Us}
\author{%
  Alexis Fox\thanks{These authors contributed equally to this work.} \quad Samuel Orellana Mateo\footnotemark[1] \quad Krish Yadav\footnotemark[1] \\
  \textbf{Yiyang Sun \quad Zachery Boner \quad Cynthia Rudin} \\
  Department of Computer Science, Duke University \\
  \texttt{alexis.fox@duke.edu, samuel.orellanamateo@duke.edu, krish.yadav@duke.edu} \\
  \texttt{yiyang.sun@duke.edu, zachery.boner@duke.edu, cynthia.rudin@duke.edu}
}

\begin{document}

\maketitle

\begin{abstract}

Practitioners using machine learning on noisy tabular data can often find simpler, more interpretable models with the same accuracy as black box models. In some cases, this is because the noise in the data induces a large \emph{Rashomon set}, that is, a large set of near-optimal models, which then frequently contains simpler models. However, our understanding of this effect from discrete hypothesis classes --- the Rashomon set's size, the diversity of its predictions, and implicit regularization --- leads to seeming contradictions in continuous hypothesis spaces, and thus does not directly establish whether noise should \emph{necessarily} induce simpler or more diverse models. We reconcile the seemingly conflicting effects by showing geometrically that noise makes simpler models available through separate mechanisms for linear, logistic, and generalized additive models. We introduce the \emph{Rashomon reducibility cost} to quantify whether a given model simplification is possible within the Rashomon set, and characterize how this cost changes under general data properties such as label noise. For practitioners working with noisy tabular data, our results suggest that simpler, more interpretable models will be included in the Rashomon set, so that black box models will generally not be needed.
\end{abstract}

\section{Introduction}

\label{sec:intro}
Many models often fit a given dataset nearly equally well; this is the \textit{Rashomon effect} of  \citet{breiman2001two_cultures,mccullagh1989generalized}. %
If many distinct models fit nearly equally well, some may be sparser, monotonically increasing in key variables, or otherwise more interpretable than the empirical optimum  \citep{semenova2022existence}.
Interpretable models are essential for high-stakes applications in credit scoring, healthcare, and criminal justice because they allow for troubleshooting \addedcite{rudin2019stop_explaining}, and the Rashomon effect is large enough in these settings that they are competitive with black boxes \citep{semenova2023noise_path, boner2024noise_without_learning, rudin2024many_good_models}.
The Rashomon effect can also help quantify uncertainty by measuring variation in predictions, i.e., \textit{predictive multiplicity} \citep{marx2020predictive_multiplicity}, across the set of good models for a dataset, called the \textit{Rashomon set}. Understanding this set's key properties can help practitioners and policymakers make better decisions \citep{rudin2024many_good_models}. \looseness -1

 A challenge is that policymakers often need to make decisions in advance -- before seeing any data. They need to decide whether to purchase a black box model from a vendor and whether that purchase is likely to be worthwhile.
 They might ask: \emph{Will I be able to drop features without losing accuracy? Will I be able to impose monotonicity along a feature without losing accuracy? How much will predictions vary across the Rashomon set? How does noise affect the Rashomon set and the simplicity of models?} 
 And in particular, \textit{can I expect to design a model that people can understand, even if I incorporate constraints?} 
 These are difficult to answer without data. Although policymakers may not have the data yet, they do possess general knowledge about the problem that could help answer these questions; e.g., they can intuit whether the prediction targets are random (``noisy'') or deterministic functions of the input. Noise is known to be a key determining factor in the size of the Rashomon set \citep{semenova2023noise_path}. If knowledge of general properties of data, such as noise, reveals information about the simplicity of models, we would like to know why and how that could happen.

Several works have studied general properties of the Rashomon set  \citep{semenova2022existence,semenova2023noise_path,boner2024noise_without_learning,hsu2022rashomon_capacity}. Those works have revealed that the Rashomon effect is \textit{amplified} by noise in the data. Conversely, adding noise (which increases the effective regularization~\citep{boner2024noise_without_learning}) reduces the complexity of the hypothesis space and can \textit{shrink} the Rashomon set. Even though the absolute size of the Rashomon set can shrink, we find that simpler models can still be competitive, suggesting the effects of a larger Rashomon set. The Rashomon Ratio~\citep{semenova2022existence}, which is  the fraction of the hypothesis space occupied by the Rashomon set, is the closest prior theory for reconciling these seemingly contradictory effects. This is because the Rashomon ratio can increase even if the Rashomon volume decreases. Such previous results have primarily used the size of the Rashomon sets through membership, counts, ratios, or volume results. However, we find that a notion of the Rashomon set's \textit{location} and \textit{shape} is required to fully understand this tradeoff and guarantee the competitiveness of simpler models. \looseness -1

\begin{figure}[b]
\centering
\includegraphics[width=.97\linewidth]{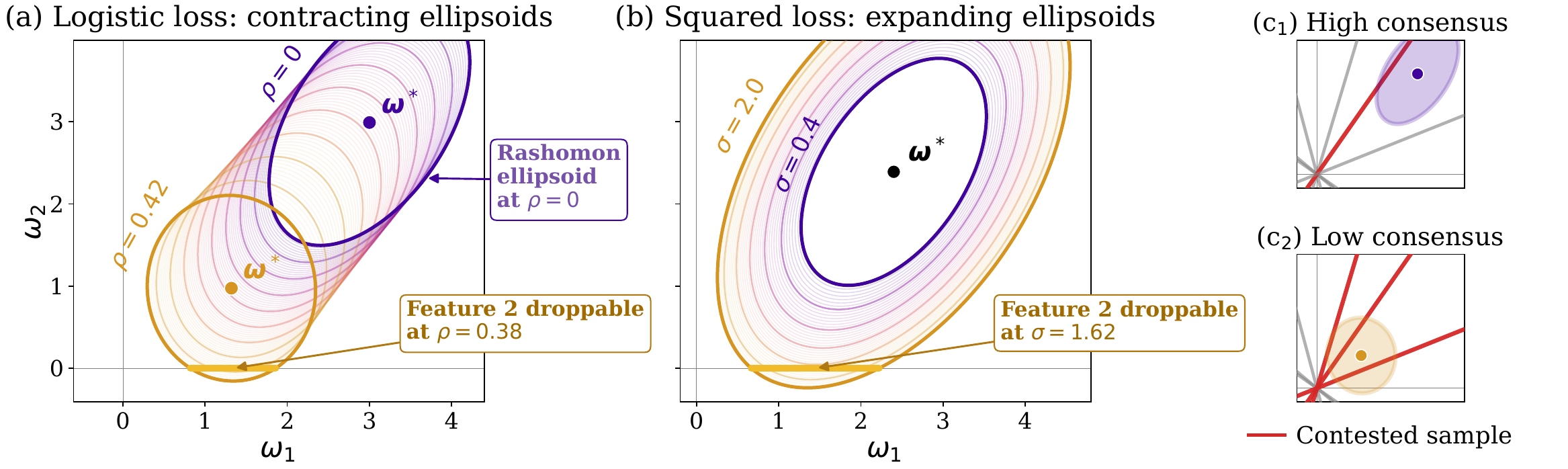}
\caption{\textbf{Two pathways by which noise drives simplicity and predictive multiplicity.}
Each ellipse represents near-optimal models at one noise level (approximate in (a), exact in (b)).
\textbf{(a)}~Logistic loss under uniform label noise with flip rate $\rho$.
The center $\boldsymbol{\omega}^*$ moves toward the origin and the ellipsoid can shrink.
\textbf{(b)}~Squared loss under additive Gaussian label noise (standard deviation $\sigma$). $\boldsymbol{\omega}^*$ is stationary and the
ellipsoid expands.
\textbf{(c$_1$, c$_2$)}~Red lines are samples' decision boundaries in parameter
space. Consensus means all near-optimal models agree on a sample's prediction
(Def.~\ref{def:rashomon-consensus}).\looseness=-1}
\label{fig:noise-paradox}
\end{figure}

In this work, we provide a unique geometric perspective on the Rashomon set that makes the answers to these very difficult theoretical questions intuitive. We show how properties of data reveal corresponding geometric properties of the Rashomon set, such as how its size changes with noise, whether features can be removed without damaging accuracy, how the set changes as features are removed, and, as features are removed, how disagreement across the set of remaining models changes. Specifically: \looseness -1

    \noindent $\bullet$ 
    For classification with linear models or generalized additive models (GAMs) under logistic loss, the volume of the Rashomon set can \textit{decrease} with increasing label noise. However, the Rashomon set is approximately ellipsoidal and moves towards the origin as regularization increases, or, equivalently, as noise increases. As this approximating ellipsoid moves towards the origin, it intersects the axes (see Fig.~\ref{fig:noise-paradox} left), so that sparser models are included in the Rashomon set. %
    
    \noindent $\bullet$ 
    As noise increases, the classification optimum approaches the origin, and
    more points can be assigned contradicting predictions by models in the Rashomon set. This is because each point in the dataset induces a hyperplane constraint from its decision boundary, which the approximating ellipsoid eventually crosses as its center approaches the origin (see Fig.~\ref{fig:noise-paradox} right).    %
   \vspace*{5pt} \\
   \noindent $\bullet$
    For ridge regression and GAMs with squared loss, as noise increases, the optimal model stays the same, and the volume of the Rashomon set \textit{expands} (see Fig.~\ref{fig:noise-paradox} middle), so more features can be dropped without leaving the Rashomon set, and predictive multiplicity increases.
    \vspace*{5pt}\\
    \noindent $\bullet$ 
    For four important settings -- ridge regression, logistic regression, squared-loss GAMs and logistic-loss GAMs -- dropping features, which eliminates part of the Rashomon set, results in \textit{lower} predictive multiplicity, i.e., higher consensus among predictions.

Together, these observations reveal distinct mechanisms by which noise induces simplicity and impacts model multiplicity.

\section{Related Work}
\label{sec:related}

\noindent \textbf{Rashomon sets and simple models.} 
The Rashomon effect has been observed throughout the modern history of statistics \citep{mccullagh1989generalized,breiman2001two_cultures}, but its impact on machine learning has only recently been recognized \citep{semenova2022existence,fisher2019mcr,semenova2023noise_path}. Some algorithms aim to calculate or approximate full Rashomon sets \citep{xin2022rashomon_trees,zhong2023sparse_gams}, or use them for variable importance analysis
\citep{fisher2019mcr,donnelly2023rid,dong2020vic}. %
Our reducibility cost (\S\ref{sec:framework}) asks the complementary question to variable importance of whether the feature can be removed while remaining inside the Rashomon set. 

\noindent \textbf{Predictive multiplicity.}
Prior work studies disagreement in predictions across good or underspecified models \addedcite{damour2022underspecification,black2022model_multiplicity}. \citet{marx2020predictive_multiplicity} introduced \emph{ambiguity}, the fraction of points whose predictions can vary across near-optimal models.  
\citet{watsondaniels2023probabilistic_multiplicity} extended this analysis to probabilistic outputs through viable prediction ranges, which can be computed by constrained nonlinear programs. \citet{hsu2022rashomon_capacity} proposed the \emph{Rashomon Capacity} as an information-theoretic aggregate measure of score variability. Our prediction bands and consensus partition (\S\ref{sec:framework}) are versions of viable prediction ranges and ambiguity using the Hessian ellipsoid, which give closed-form prediction bands and tests for whether they contain zero. 

\noindent \textbf{Noise and regularization.}
Learning from noisy labels has been widely studied \addedcite{natarajan2013learning_noisy}, and noise acts as a form of implicit regularization in several settings~\citep{bishop1995noise_tikhonov,damian2021label_noise_flat,dhifallah2021noise_injection,vivien2022label_noise_lasso}. Recent work on the Rashomon set observes a closely related phenomenon, where increasing noise tends to surface simpler-yet-accurate models~\citep{semenova2023noise_path,boner2024noise_without_learning}. These observations leave a geometric tension unresolved. Regularization and restricted function classes can shrink the Rashomon set, while %
empirically, adding noise appears to make simpler models more available. %
This suggests that size alone cannot explain when simpler models exist. For linear models and fixed-basis GAMs, we show how expansion or movement of the Rashomon set helps resolve this.

\section{Notation and Definitions}
\label{sec:setup}

For a given training dataset $\{(\mathbf{x}_i, y_i)\}_{i=1}^n$, we study models $f_{\w}$ with coefficient vector $\w\in\mathbb{R}^m$ in a fixed model class. We define their regularized training loss as
\[
    \Lcal(\w) \;=\; \tfrac{1}{n}\sum_{i=1}^n \phi\bigl(f_{\w}(\mathbf{x}_i), y_i\bigr) + \tfrac{\lambda}{2}\|\w\|_2^2.
\]
Here, $\phi$ is the loss for a single example and $\lambda>0$ is the regularization parameter.
Let $\wstar = \arg\min_{\w} \Lcal(\w)$ denote the empirical risk minimizer (ERM). For a relative loss tolerance $\epsilon > 0$, the \emph{Rashomon set} contains all models whose loss is within a factor $(1+\epsilon)$ of the ERM:
\[
    \Rcal_\epsilon \;=\; \bigl\{ \w \in \mathbb{R}^m : \Lcal(\w) \leq (1+\epsilon)\,\Lcal(\wstar) \bigr\}.
\]
For a general loss, $\Rcal_\epsilon$ need not have a closed form expression. We therefore work with a second-order Taylor expansion of $\Lcal$ at $\wstar$ (where $\nabla\Lcal(\wstar) = \mathbf{0}$), to define the \emph{Hessian ellipsoid}:
\[
    \Rhat_\epsilon \;=\; \bigl\{ \w \in \mathbb{R}^m : (\w - \wstar)^\top \Hmat (\w - \wstar) \leq 2\epsilon\,\Lcal(\wstar) \bigr\},
    \qquad \Hmat = \nabla^2 \Lcal(\wstar).
\]
This closed-form ellipsoid is centered at $\wstar$, with principal axes along the eigenvectors of $\Hmat$. Note that because $\Lcal$ includes the $\ell_2$ penalty, its Hessian $\Hmat$ includes the term $\lambda\I$. For squared loss (linear regression and fixed-basis GAM regression), $\Lcal$ is exactly quadratic and $\Rhat_\epsilon = \Rcal_\epsilon$; for logistic loss (logistic regression and fixed-basis GAM classification), $\Rhat_\epsilon$ is a local second-order approximation of $\Rcal_\epsilon$. Note that for $\lambda>0$, every objective we consider is strictly convex and has a unique minimizer, and its Rashomon set is convex and connected. The disjoint Rashomon sets that arise for discrete or non-convex hypothesis classes \citep{semenova2022existence} do not occur in our setting. %

We develop the framework for three problems, each specified by $f_{\w}$, $\phi$, and the resulting $\Hmat$.

\paragraph{Linear regression.}
For labels $y_i\in\mathbb{R}$, we use
$f_{\w}(\mathbf{x}_i)=\w^\top\mathbf{x}_i$ and
$\phi(f_{\w}(\mathbf{x}_i),y_i)=\tfrac12(y_i-\w^\top\mathbf{x}_i)^2$. Thus $\Lcal(\w)=\tfrac{1}{2n}\|\y-\X\w\|_2^2+\tfrac{\lambda}{2}\|\w\|_2^2$ and $\Hmat=\hat\Sigma+\lambda\I$, where $\hat\Sigma := \tfrac1n\X^\top\X$ is the empirical second-moment matrix.

\paragraph{Logistic regression.}
For binary labels $y_i\in\{0,1\}$, let
$\xi_i=f_{\w}(\mathbf{x}_i)=\w^\top\mathbf{x}_i$ be the logit. We use
$\phi(\xi_i,y_i)=\log(1+e^{\xi_i})-y_i \xi_i$.
Then
$\Hmat=\tfrac1n\X^\top\mathbf{W}\X+\lambda\I$,
where $\mathbf{W}=\mathrm{diag}(s_i(1-s_i))$ and
$s_i=\expit((\wstar)^\top\mathbf{x}_i)$, writing
$\expit(\xi)=e^{\xi}/(1+e^{\xi})$ for the logistic CDF, which inverts the logit function.

\added{\paragraph{Generalized additive models (GAMs).}}

For GAMs, following \addedcite{hastie1990gam,lou2012intelligible_models,lou2013ga2m}, we fix the basis functions before fitting and vary only the coefficients. For feature $j$, let $h_{j,1},\ldots,h_{j,B_j}$ be its $B_j$ basis functions, centered over the training samples. The component function for feature $j$ and the additive predictor are
\[
    f_j(x_j)=\sum_{k=1}^{B_j}\omega_{j,k}h_{j,k}(x_j),
    \qquad
    f_{\w}(\mathbf{x})=\omega_0+\sum_{j=1}^p f_j(x_j).
\]
Here, $\w_j=(\omega_{j,1},\ldots,\omega_{j,B_j})^\top$ is the coefficient block for feature $j$, and $\omega_0$ is the intercept, so the full coefficient vector is $\w=(\omega_0,\w_1^\top,\ldots,\w_p^\top)^\top\in\mathbb{R}^m$, with $m=1+\sum_{j=1}^p B_j$. The design matrix is $\widetilde{\mathbf{Z}}=[\mathbf{1}\mid\widetilde{\mathbf{Z}}_1\mid\cdots\mid\widetilde{\mathbf{Z}}_p]$, where $(\widetilde{\mathbf{Z}}_j)_{i,k}=h_{j,k}(x_{i,j})$. Squared-loss and logistic GAMs are therefore the linear and logistic regression models above with $\X$ replaced by $\widetilde{\mathbf{Z}}$, and $\Hmat$ and $\hat\Sigma$ changing likewise.

\paragraph{Noise models.} We consider the following noise models in \S\ref{sec:dynamics} when studying how the Rashomon set evolves under label noise. For classification, we add uniform label noise by independently flipping each original label $y_i$ with probability $\rho\in[0,1/2)$. We also  analyze the corresponding expected noisy logistic loss:
\[
\Lcal_\rho(\w) \;=\; \tfrac{1}{n}\sum_{i=1}^n
\bigl[(1-\rho)\,\phi(\xi_i, y_i)
+ \rho\,\phi(\xi_i, 1-y_i)\bigr]
+ \tfrac{\lambda}{2}\|\w\|_2^2,
\]
where $\xi_i=f_{\w}(\mathbf{x}_i)$. We write $\wstar(\rho)$ for its minimizer and $\Hmat(\rho) = \nabla^2 \Lcal_\rho(\wstar(\rho))$ for the Hessian at that minimizer.
For regression, we consider additive label noise, $\tilde y_i = y_i + \varepsilon_i$ with $\varepsilon_i \stackrel{\text{i.i.d.}}{\sim} \mathcal{N}(0, \sigma^2)$. We write $\w^*(\sigma)$ for the empirical risk minimizer on the noisy labels and $\w^*(0)$ for the minimizer on the original labels under the same ridge objective. Thm.~\ref{thm:regression-dynamics} below considers the loss averaged over the added noise.

\begin{table}[htbp]
\centering
\caption{Summary of model, loss, and noise settings analyzed in this paper. All models use ridge regularization with $\lambda>0$. Approximation bounds for logistic loss are provided in App.~\ref{app:experiments:bootstrap}.}
\label{tab:analyzed-settings}
\small
\begin{tabular}{@{}p{0.30\linewidth}p{0.10\linewidth}p{0.23\linewidth}p{0.27\linewidth}@{}}
\toprule
Model & Loss & Noise Type & Rashomon Set Geometry \\
\midrule
Linear regression & Squared & Gaussian & Exact ellipsoid \\
Fixed-basis GAM regression & Squared & Gaussian & Exact ellipsoid \\
Logistic regression & Logistic & Uniform label noise & Hessian approximation \\
Fixed-basis GAM classification & Logistic & Uniform label noise & Hessian approximation \\
\bottomrule
\end{tabular}
\end{table}

\section{The Rashomon Reducibility Cost}
\label{sec:framework}

Suppose we would like to know whether a simpler, or otherwise constrained, model exists for our objective, within an acceptable loss tolerance. For instance, we might like to drop a subset of features, or remove a GAM component function. Doing so may increase the loss relative to the empirical risk minimizer (ERM), possibly by more than we find acceptable. Many such questions can be (surprisingly) answered by a simple geometric test.

We start with a single linear constraint on the coefficients,  $\bm{v}^\top\bm{\omega}=0$. Many constraints already take this form: dropping feature $j$ requires $\omega_j=0$, which is $\bm{v}=\mathbf{e}_j$ (where $\mathbf{e}_j$ is the $j$-th standard basis vector). The relation $2\omega_2-4\omega_3=0$, which ties two coefficients together, is $\bm{v}=(0,\,2,\,-4,\,0,\,\ldots)^\top$. Taking $\bm{v}=\mathbf{z}(\mathbf{x})$, the input or basis vector at a sample, makes $\bm{v}^\top\bm{\omega}$ that sample's prediction, which we can constrain if desired. For any such $\bm{v}$, the Rashomon ellipsoid determines exactly how far the coefficients can move while staying inside the Rashomon set, shown in Thm.~\ref{thm:directional_bound}.

\newcommand{\TheoremDirectionalBound}{%
For any $\bm{v}\in\mathbb{R}^m$ and any $\bm{\omega}\in\Rhat_\epsilon$,
\[
    |\bm{v}^\top(\bm{\omega}-\wstar)|
    \le
    \sqrt{2\epsilon\,\Lcal(\wstar)\,\bm{v}^\top\Hmat^{-1}\bm{v}},
\]
for $\bm{v}\neq\mathbf{0}$ this bound is attained by the models $\bm{\omega}_\pm=\wstar\pm\sqrt{2\epsilon\Lcal(\wstar)\big/(\bm{v}^\top\Hmat^{-1}\bm{v})}\;\Hmat^{-1}\bm{v}\in\Rhat_\epsilon$.
}

\begin{theorem}\label{thm:directional_bound}
\TheoremDirectionalBound
\end{theorem}

The proof is in App.~\ref{app:proof_general_constraints}. \citet{turbal2025ellice} derive this one-dimensional bound to evaluate the robustness of individual counterfactual explanations. However, we may want a set of constraints, e.g., we might allow dropping multiple features or flattening an entire GAM component. We therefore extend the bound to arbitrary multidimensional linear constraints. Each row of $\mathbf{A}$ specifies a linear equation on the weights, and stacking (linearly independent) rows enforces these equations jointly. Stacking $k$ linearly independent rows gives $\mathbf{A}\in\mathbb{R}^{k\times m}$ and we can impose $\mathbf{A}\bm{\omega}=\mathbf{0}$; the case $k=1$ is $\mathbf{A}=\bm{v}^\top$ above. 

The cost of meeting constraints is the \emph{Rashomon reducibility cost} (Def.~\ref{def:rashomon_cost}), which measures the minimum increase in the quadratic approximation required to satisfy a given constraint; it coincides with the exact loss increase under squared loss. We define a corresponding test, whereby a model satisfying the constraint exists within the Rashomon set (represented as an ellipsoid in parameter space) exactly when its cost, $\Delta_\mathbf{A}$, is at most the Rashomon loss tolerance, $\epsilon\Lcal(\wstar)$. This is an especially convenient calculation, as the ERM and Hessian are computed once, and each constraint can then be checked in closed form without refitting new models. 

\begin{definition}[Rashomon reducibility cost]
\label{def:rashomon_cost}
For a constraint matrix $\mathbf{A}\in\mathbb{R}^{k\times m}$ with full row rank, define
$
    \Delta_\mathbf{A}
    :=
    \tfrac12(\mathbf{A}\wstar)^\top
    \bigl(\mathbf{A}\Hmat^{-1}\mathbf{A}^\top\bigr)^{-1}
    (\mathbf{A}\wstar).
$
We call $\Delta_\mathbf{A}$ the \emph{Rashomon reducibility cost} of the
constraint $\mathbf{A}\w=\mathbf{0}$.

\end{definition}

Equivalently, $\Delta_\mathbf{A}=\min_{\bm\omega :  \mathbf{A}\bm{\omega}=\mathbf{0}}\tfrac12(\bm{\omega}-\wstar)^\top\Hmat(\bm{\omega}-\wstar)$, the smallest increase in the quadratic loss approximation needed to satisfy the constraint; this equals the exact increase under squared loss. We compare this to the \emph{Rashomon loss tolerance} $\epsilon \Lcal(\wstar)$, the largest loss increase over the ERM that remains within $\Rhat_\epsilon$.

\newcommand{\TheoremConstraintFeasibility}{%
Let $\mathbf{A}\in\mathbb{R}^{k\times m}$ have full row rank. Then, there exists $\bm{\omega}\in\Rhat_\epsilon$ with
$\mathbf{A}\bm{\omega}=\mathbf{0}$ if and only if
$
    \Delta_\mathbf{A}\le \epsilon\,\Lcal(\wstar).
$
}

\begin{theorem}[Linear equality constraint enforceability]\label{thm:constraint_feasibility}
\TheoremConstraintFeasibility
\end{theorem}

The proof is in App.~\ref{app:proof_general_constraints}. In addition to general linear constraints, for GAMs with stepwise component functions, we can also enforce the monotonicity of the shape function for a single feature. Such an $f_j$ is piecewise constant, taking the value $\omega_{j,k}$ on bin $k$, so it is nondecreasing exactly when its successive bin heights never decrease. We therefore minimize the same quadratic cost over the cone $\mathcal{C}=\{\mathbf{u}:\mathbf{D}\mathbf{u}\ge\mathbf{0}\}$, where $\mathbf{D} \in \mathbb{R}^{(B_j-1)\times B_j}$ takes successive differences of the coefficients, $(\mathbf{D}\bm{\omega}_j)_k = \omega_{j,k+1} - \omega_{j,k}$.
Because this is an inequality rather than an equality, it is not of the form $\mathbf{A}\bm{\omega}=\mathbf{0}$; Cor.~\ref{cor:monotonicity-cone} in App.~\ref{app:proof_general_constraints} gives the resulting enforceability test and its proof, stated for a general cone $\mathcal{C}=\{\mathbf{u}:\mathbf{D}\mathbf{u}\ge\mathbf{0}\}$. App.~\ref{app:table-specializations} collects the other constraints on a single block that take this form, and records how the cone changes if the block is reparametrized.

Such constraints address practical concerns regarding data acquisition and model interpretability. For instance, some features (e.g., medical tests) can be expensive to obtain, and a practitioner may want to remove them if it does not harm model performance. Monotonicity constraints can align a model with domain knowledge or policy \citep{rudin2024many_good_models}; e.g., predicted diabetes risk should not decrease as glucose rises, or predicted credit risk should not decrease as prior defaults increase. On the prediction side, a practitioner may want to know whether all near-optimal models agree on a patient's predicted diagnosis, or whether it is contested. 

Tab.~\ref{tab:costs} lists instantiations of the Rashomon reducibility cost, i.e., the test $\Delta_{\mathbf A} \leq \epsilon \Lcal(\wstar)$ applied to different choices of $\mathbf A$ in the linear constraint $\mathbf{A} \w = \mathbf{0}$. These include dropping features or component functions, enforcing monotonicity, and testing whether individual predictions are contested. 

\begin{table}[htbp]
  \centering
  \caption{Specializations of $\Delta_\mathbf{A}$. Each row describing an equality constraint
\label{tab:costs}
  follows from Thm.~\ref{thm:directional_bound}, and is enforceable in the Hessian ellipsoid $\Rhat_\epsilon$
  iff $\Delta_\mathbf{A}\leq \epsilon\,\Lcal(\wstar)$. The monotonicity row uses
  the analogous cost of projection onto the cone (Cor.~\ref{cor:monotonicity-cone}). Constraints on parameters address
  questions about model structure, such as simplicity and component function shape, whereas constraints on predictions address (dis)agreement among models. Here, $\mathbf{E}_S^\top$ selects the coefficients in $S$, $\mathbf{V}_j^\top$ selects GAM block $j$, and $\mathbf{D}$
encodes within-block equality or monotonicity constraints. Full definitions and derivations are in
App.~\ref{app:table-specializations}.}
  \label{tab:specializations}
  \small
  \begin{tabular}{@{}lll@{}}
  \toprule
  Question & $\mathbf{A}$ & $\Delta_\mathbf{A}$ \\
  \midrule
  \multicolumn{3}{@{}l}{\emph{Parameter-side}} \\
  Drop feature $j$ (linear/logistic) & $\mathbf{e}_j^\top$ &
    $\tfrac12(\omega^*_j)^2 \big/ [\Hmat^{-1}]_{j,j}$ \\
  Drop feature subset $S$ & $\mathbf{E}_S^\top$ &
    $\tfrac12(\w^*_S)^\top\bigl[[\Hmat^{-1}]_{S,S}\bigr]^{-1}\w^*_S$ \\
  Drop GAM block $j$ & $\mathbf{V}_j^\top$ &
    $\tfrac12(\w^*_j)^\top\bigl[[\Hmat^{-1}]_{j,j}\bigr]^{-1}\w^*_j$ \\
  Bin merge / flatten in block $j$ & $\mathbf{D}\mathbf{V}_j^\top$ &
    $\tfrac12(\mathbf{D}\w^*_j)^\top\bigl[\mathbf{D}[\Hmat^{-1}]_{j,j}\mathbf{D}^\top\bigr]^{-1}(\mathbf{D}\w^*_j)$ \\
  Monotone $f_j$ & cone $\mathcal{C}$ &
    $\tfrac12\min_{\mathbf{u}\in\mathcal{C}}(\w^*_j-\mathbf{u})^\top\bigl[[\Hmat^{-1}]_{j,j}\bigr]^{-1}(\w^*_j-\mathbf{u})$ \\
  \midrule
  \multicolumn{3}{@{}l}{\emph{Prediction-side at sample $\mathbf{z}$, with $f_{\bm\omega}(\mathbf{x})=\w^\top\mathbf{z}(\mathbf{x})$}} \\
  {Sample on decision boundary} ($\mathbf{z}^\top\w=0$) & $\mathbf{z}^\top$ &
    $\tfrac12(\mathbf{z}^\top\wstar)^2 \big/ \mathbf{z}^\top\Hmat^{-1}\mathbf{z}$ \\
  \bottomrule
  \end{tabular}
  \end{table}

\newcommand{\TheoremMonotonicity}{
A monotone shape function $f_j$ exists in $\Rhat_\epsilon$ if and only if
\[
    \tfrac12\min_{\mathbf{u} \in \mathcal{C}} \left[(\w^*_j - \mathbf{u})^\top \left[ [\Hmat^{-1}]_{j,j} \right]^{-1} (\w^*_j - \mathbf{u})\right] \;\leq\; \epsilon\,\Lcal(\wstar).
\]
}

To describe how predictions vary within the ellipsoid, we write $f_{\w}(\mathbf{x})=\mathbf{z}(\mathbf{x})^\top\w$,
where $\mathbf{z}(\mathbf{x})$ is the input vector for linear/logistic models, or the vector of basis function values, including the intercept, for GAMs. The directional bound in Thm.~\ref{thm:directional_bound} gives the following prediction band.

\begin{definition}[Prediction band]\label{def:prediction-band}
The \emph{prediction band} at a sample $\mathbf{z}$ is $\mathbf{z}^\top \wstar \pm \sqrt{2\epsilon\,\Lcal(\wstar)\,\mathbf{z}^\top \Hmat^{-1}\mathbf{z}}$, which equals the range of predictions for models in the Rashomon set $\{\mathbf{z}^\top\w : \w \in \Rhat_\epsilon\}$. For classification, these are logits; applying the sigmoid $\expit$ gives probabilities.
\end{definition}

This is called a tethered hacking interval on the predictions \citep{CokerRuKi21} and \citet{watsondaniels2023probabilistic_multiplicity} also use it as a viable prediction range for models in $\Rhat_\epsilon$. For classification, if we want a point to be contested in the Rashomon set (i.e., the point is classified both ways by functions in the Rashomon set), then by continuity, there must be a function in the Rashomon set where the point is on the decision boundary.

\begin{definition}[Rashomon consensus]\label{def:rashomon-consensus}
The Rashomon set is in \emph{consensus} on a sample $(\mathbf{z}_i, y_i)$ if every model in $\Rhat_\epsilon$ assigns it the same label, and the sample is \emph{contested} otherwise. If the set is in consensus, the consensus is \emph{correct} if $\mathbf{1}_{\mathbf{z}_i^\top \wstar > 0} = y_i$ and \emph{incorrect} otherwise.
\end{definition}

We discussed earlier that placing a sample $\mathbf{z}$ on the decision boundary is equivalent to enforcing the constraint $\mathbf{z}^\top\bm{\omega}=0$, which is $\bm{v}=\mathbf{z}$ in Thm.~\ref{thm:directional_bound}. Its cost is
$
    \Delta_{\mathbf{z}}=(\mathbf{z}^\top\wstar)^2\big/(2\,\mathbf{z}^\top\Hmat^{-1}\mathbf{z}),
$
the minimum loss increase that the quadratic approximation assigns to reaching that boundary, and for convenience, we write $\Delta_i:=\Delta_{\mathbf{z}_i}$ for sample index $i$. If $\mathbf{z}=\mathbf{0}$, every model gives logit zero, the prediction band is $\{0\}$, and the set is in consensus.

\newcommand{\TheoremConsensusTest}{
Let $\mathbf{z}_i\neq\mathbf{0}$. If the Rashomon set is not in consensus on sample $i$, then $\Delta_i\le\epsilon\,\Lcal(\wstar)$. Conversely, if $\Delta_i<\epsilon\,\Lcal(\wstar)$, then the Rashomon set is not in consensus on sample $i$.
}

\begin{theorem}[Consensus test]\label{thm:consensus-test}
\TheoremConsensusTest
\end{theorem}

By Thm.~\ref{thm:directional_bound}, prediction $\mathbf{z}_i^\top\bm{\omega}$ ranges over the prediction band as $\bm{\omega}$ ranges over $\Rhat_\epsilon$, so models assign different labels to the sample when that band contains both positive and negative logits; $\Delta_i<\epsilon\,\Lcal(\wstar)$ is that condition translated into costs. The two directions differ only in the boundary case $\Delta_i=\epsilon\,\Lcal(\wstar)$, where zero is an endpoint of the band rather than interior to it.

Our definition of contested samples adapts
\citet{marx2020predictive_multiplicity}'s \emph{ambiguity} to the Hessian ellipsoid. For regression, an analogous criterion is whether the prediction band contains a reference value, such as zero for a centered target.

Both parameter-side and prediction-side questions have similar geometry, as feature $j$ is droppable when
$\Rhat_\epsilon$ intersects $\{\omega_j = 0\}$, and sample $i$ can be contested only if it intersects $\{\mathbf{z}_i^\top\w
= 0\}$. We now use the preceding results to study how label noise shifts $\wstar$, $\Hmat$, and $\Lcal(\wstar)$, and hence which constraints will enter or leave $\Rhat_\epsilon$.

\section{Geometric Pathways of the Rashomon Set Under Increasing Noise} %
\label{sec:dynamics}
While \citet{semenova2022existence, semenova2023noise_path, boner2024noise_without_learning} discuss discrete hypothesis classes and how noise translates into regularization, they do not focus on continuous hypothesis spaces and the geometry of the Rashomon set.  Continuous hypothesis spaces with squared loss have been studied under feature noise, where ridge regression's Rashomon ratio grows with noise variance  \citep{semenova2023noise_path}. 
For classification in continuous spaces, we mentioned earlier two conflicting results: (i) that noise leads to regularization, which \textit{reduces} the size of the Rashomon set, and conversely, (ii) as noise is added, the Rashomon set seems to contain simpler models, which indicates it might be \textit{increasing} in size. In (\S\ref{sec:dynamics:classification}), we reconcile these two observations; as it turns out, the Rashomon set need not grow at all. Its volume tends to a finite limit, and on most of our datasets it shrinks; what makes simpler models available is that the set moves toward the origin. For linear models under squared loss, by contrast, label noise expands the Rashomon ellipsoid without moving its center, allowing it to include simpler functions (\S\ref{sec:dynamics:regression}).

In (\S\ref{sec:dynamics:ordering}), we discuss how feature correlation can impact these dynamics, as correlated features lead to lower reducibility costs, making features easier to drop without losing accuracy. In (\S\ref{sec:dynamics:consensus-noise}), we show how imposing simplicity constraints raises consensus among predictions.  \looseness -1

\subsection{Label Noise Increases Simplicity and
 Multiplicity}
\label{sec:dynamics:simplicity}
\subsubsection{Ridge Regression and Squared-Loss GAMs}
\label{sec:dynamics:regression}
As we will show, under additive label noise, the expected squared-loss objective has a simple
geometric interpretation. Averaging over the noise adds a constant to the
objective, so its minimizer and Hessian remain fixed while the loss tolerance increases. Thus, the ellipsoid keeps its center and shape but
grows in radius as the noise level increases. This is specific to squared loss. Classification is different and will be discussed in \S\ref{sec:dynamics:classification}.

\newcommand{\TheoremRegressionDynamics}{%
Fix the inputs $\X$, labels $\y$, and $\lambda,\epsilon>0$.
Consider ridge regression or a fixed-basis GAM with squared loss. For $\sigma\geq0$,
let $\boldsymbol\chi\sim\mathcal N(\mathbf0,\sigma^2\I_n)$ and define the expected
noisy objective
$
    \overline{\Lcal}_\sigma(\bm\omega)
    :=\E_{\boldsymbol\chi}\left[
    \frac{1}{2n}\|\y+\boldsymbol\chi-\X\bm\omega\|_2^2
    +\frac{\lambda}{2}\|\bm\omega\|_2^2\right].
$
Write $\Rcal_\epsilon(\sigma)$ for its exact Rashomon set. Then:

   \quad\textit{(i)} The expected objective satisfies
    $\overline{\Lcal}_\sigma(\bm\omega)=\Lcal(\bm\omega)+\frac{\sigma^2}{2}$.
    Consequently, its optimizer $\wstar$, Hessian $\Hmat$, and reducibility
    costs $\Delta_{\mathbf A}$ are independent of $\sigma$.

    \quad\textit{(ii)} The exact Rashomon set is 
    $
        \Rcal_\epsilon(\sigma)
        =\left\{\bm\omega:
        (\bm\omega-\wstar)^\top\Hmat(\bm\omega-\wstar)
        \leq 2\epsilon\Lcal(\wstar)+\epsilon\sigma^2\right\},
    $ which is an ellipsoid.
    These sets are nested as $\sigma$ increases, with fixed center and axis
    directions.

    \quad\textit{(iii)} For every constraint matrix $\mathbf A$ with full row rank, there
    exists a model in $\Rcal_\epsilon(\sigma)$ satisfying
    $\mathbf A\bm\omega=\mathbf0$ if and only if
    $        \Delta_{\mathbf A} \leq \epsilon\Lcal(\wstar) + \frac{\epsilon\sigma^2}{2} \iff
        \sigma \geq \sqrt{2\max\left\{0,
        \frac{\Delta_\mathbf{A}}{\epsilon}-\Lcal(\wstar)\right\}}.
    $
}

\begin{theorem}[Regression dynamics]\label{thm:regression-dynamics}
\TheoremRegressionDynamics
\end{theorem}

This threshold is $0$ if the constraint's cost is already within the original loss tolerance. See App.~\ref{app:regression-dynamics} for the proof. This result explains why adding label noise allows us to observe that simpler models are in the Rashomon set: its volume grows with noise.

\subsubsection{Logistic Regression and Logistic-Loss GAMs}
\label{sec:dynamics:classification}
 For classification, there are different geometric reasons why we observe simple models and increased multiplicity.
We will show that as the label flip rate $\rho$ approaches $1/2$, the empirical optimum $\wstar(\rho)$ moves towards $\mathbf{0}$, moving the ellipsoid’s center toward the origin as labels become less informative. This alone will allow sparser models to enter the Rashomon set and create increased multiplicity.
Meanwhile, predicted probabilities approach $0.5$, where loss curvature is greatest. For a fixed loss tolerance, greater curvature narrows the ellipsoid, so this sometimes decreases the size of the Rashomon set. At the same time, the Rashomon tolerance increases and expands the Rashomon set. 
The tolerance is bounded above by $\epsilon\log 2$ rather than increasing without bound. 

To recap, in regression, constraints become enforceable because the loss tolerance increases; in classification, they become enforceable because their reducibility costs tend to zero while the tolerance may stay the same or approach a positive limit. We characterize the geometry for classification in the following theorem.
\newcommand{\TheoremClassificationDynamics}{%
Consider $\ell_2$-regularized logistic regression over $m$ features, or a fixed-basis GAM
with logit link, with $\lambda>0$, under the expected loss with uniform label
noise for $\rho\in[0,1/2]$. Then:
\begin{enumerate}
    \renewcommand{\theenumi}{\roman{enumi}}
    \renewcommand{\labelenumi}{(\theenumi)}
    \item The optimizer (which is at the center of the ellipsoid) moves towards the origin at rate    $\|\wstar(\rho)\|_2\leq\|\bm{c}\|_2(\tfrac12-\rho)/\lambda$, where $\bm{c}=\X^\top(2\y-\mathbf{1})/n$.

    \item The Hessian satisfies $\Hmat(\rho)\preceq\frac14\hat\Sigma+\lambda\I$ for every $\rho$
    and converges to this value as $\rho\to1/2$, so curvature is greatest in the limit.

    \item The optimal loss $\Lcal_\rho(\wstar(\rho))$ is nondecreasing in $\rho$ and converges to $\log 2$, so the Rashomon loss tolerance rises to $\epsilon\log 2>0$.
\end{enumerate}
}

\newcommand{\CorollaryClassificationVolume}{%
Under the assumptions of Thm.~\ref{thm:classification-dynamics}, the ellipsoid volume
approaches a finite, positive limit as $\rho\to1/2$,
$
    \operatorname{Vol}(\Rhat_\epsilon(\rho))
    \to V_m(2\epsilon\log 2)^{m/2}
    \det\!\left(\tfrac14\hat\Sigma+\lambda\I\right)^{-1/2},
$
where $V_m$ is the volume of the unit ball in $\mathbb{R}^m$.
}

\newcommand{\CorollaryClassificationEnforceable}{%
Under the assumptions of Thm.~\ref{thm:classification-dynamics}, for every constraint matrix
$\mathbf{A}$ with full row rank, the reducibility cost satisfies
$0\leq\Delta_\mathbf{A}(\rho)\leq C(\tfrac12-\rho)^2$, where $C\geq0$ 
depends only on the data and $\lambda$. Hence $\mathbf{A}\w=\mathbf{0}$ becomes enforceable
in $\Rhat_\epsilon(\rho)$ as $\rho\to1/2$.
}

\begin{theorem}[Classification dynamics]\label{thm:classification-dynamics}
 \TheoremClassificationDynamics
\end{theorem}

Part (i) moves the center, part (ii) controls the shape, and part (iii) controls the size. The last two determine the volume.

\begin{corollary}[Limiting ellipsoid volume]\label{cor:classification-volume}
\CorollaryClassificationVolume
\end{corollary}

Parts (i) and (ii) can be used to bound the cost of a constraint. The origin satisfies $\mathbf{A}\w=\mathbf{0}$ for every $\mathbf{A}$, so $\Delta_\mathbf{A}(\rho)\leq\tfrac12\wstar(\rho)^\top\Hmat(\rho)\wstar(\rho)$, the estimated cost of moving from the optimum to the origin. Part (ii) bounds $\Hmat(\rho)$ within that formula, and part (i) derives $\wstar(\rho)$'s upper bound. Together, we get an upper bound on $\Delta_\mathbf{A}$, as follows:

\begin{corollary}[Eventual enforceability]\label{cor:classification-enforceable}
\CorollaryClassificationEnforceable
\end{corollary}

The proofs are deferred to App.~\ref{app:classification-dynamics}.
Cor.~\ref{cor:classification-volume}  and \ref{cor:classification-enforceable} show what we discussed -- Cor.~\ref{cor:classification-volume} says the Rashomon set converges to a fixed volume as noise increases, while Cor.~\ref{cor:classification-enforceable} says that it moves towards the origin, and we can estimate the reducibility cost from the data and regularization.

\begin{wrapfigure}{r}{0.36\linewidth}
\vspace{-40pt}
\centering
\includegraphics[width=\linewidth]{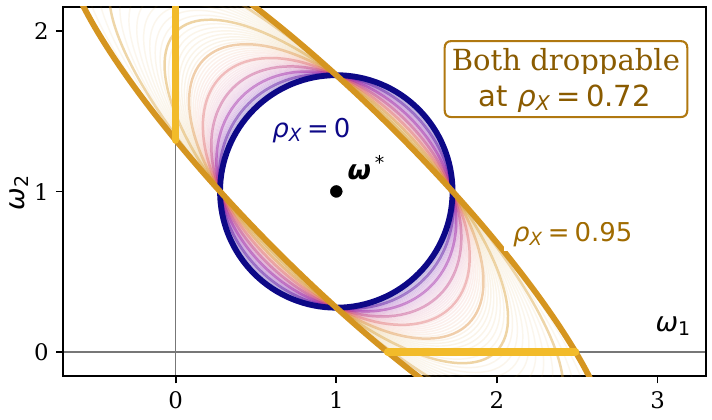}
\caption{Increasing feature correlation elongates the ellipsoid toward the coordinate axes. Both features can be dropped at $\rho_{X}$=0.72.} %
\label{fig:correlation_ellipsoid}

\end{wrapfigure}

\subsection{Which Constraints Become Enforceable First?}
\label{sec:dynamics:ordering}

\S\ref{sec:dynamics:simplicity} shows that every constraint eventually becomes enforceable; we now characterize which become enforceable first. The per-feature reducibility cost $\Delta_j$ from \S\ref{sec:framework} depends on two quantities: how large the fitted coefficient $\omega_j^*$ is, and how correlated feature $j$ is with the remaining features. The Hessian ellipsoid stretches along directions where features are correlated, reaching closer to the hyperplane $\{\omega_j = 0\}$, as visualized in Fig.~\ref{fig:correlation_ellipsoid}. The following corollary shows how the cost depends on both factors.

\newcommand{\CorollaryFeatureCost}{%
For $\ell_2$-regularized linear regression on standardized features ($\hat\Sigma_{jj}=1 \;\forall j$), the reducibility cost of dropping feature $j$ is
$    \Delta_j \;=\; \tfrac12(\omega^*_j)^2\,\bigl(1 + \lambda - R_j^2(\lambda)\bigr)
$
where we have $R_j^2(\lambda) := \hat\Sigma_{j,-j}(\hat\Sigma_{-j,-j} + \lambda \I_{m-1})^{-1}\hat\Sigma_{-j,j}$.
Here, $-j$ denotes the other $m-1$ features, so $\hat\Sigma_{j,-j}\in\mathbb{R}^{1\times(m-1)}$ is row $j$ of $\hat\Sigma$ without entry $j$, $\hat\Sigma_{-j,-j}\in\mathbb{R}^{(m-1)\times(m-1)}$ is $\hat\Sigma$ without row and column $j$, and $\hat\Sigma_{-j,j}=\hat\Sigma_{j,-j}^\top\in\mathbb{R}^{(m-1)\times1}$.
}

\begin{corollary}[Feature drop cost]\label{cor:feature_drop_cost}
\CorollaryFeatureCost
\end{corollary}

Therefore, at a fixed noise level, a smaller $|\omega_j^*|$ or a larger $R_j^2(\lambda)$ lowers the cost of dropping feature $j$, holding the other quantities fixed. App.~\ref{app:cigar} proves the corollary and derives the corresponding costs for logistic regression and fixed-basis GAMs.

\subsection{Constrained Rashomon Sets Have Higher Consensus}
\label{sec:dynamics:consensus-noise}

\S\ref{sec:dynamics:ordering} identifies which features have the smallest reducibility cost and therefore drop first with noise. Once a practitioner imposes such constraints, they work inside a sparsified slice of the Rashomon set. We show that this slice always has at least as much predictive consensus as the full set. 

For a feature subset $K$, let $\mathcal{S}_K := \Rhat_\epsilon \cap \{\w : \omega_j = 0 \;\forall j \notin K\}$ be the slice supported on $K$, with the loss threshold measured relative to $\wstar$ (the optimum before dropping features). We write $\mathrm{Cont}(\mathcal{S})$ for the set of contested test points, whose predicted labels differ across models in $\mathcal{S}$. \looseness -1

\newcommand{\PropositionConsensus}{%
For any feature subset $K$ and any noise level, $\mathrm{Cont}(\mathcal{S}_K) \subseteq \mathrm{Cont}(\Rhat_\epsilon)$.
}

\begin{proposition}[Consensus under sparsification]\label{prop:sparsification_consensus}
\PropositionConsensus
\end{proposition}
The proof is in App.~\ref{app:noise-consensus}. Prop.~\ref{prop:sparsification_consensus} shows that any test point contested
after sparsification was already contested in the full Rashomon set. This bounds the number of prediction patterns, because prediction patterns can
vary only on contested points. Therefore, sparsification reduces the upper bound on the number of possible patterns. \looseness -1

\paragraph{Pattern diversity.} The contested set controls the number of distinct prediction patterns. Let $P(\mathcal{S}) = \bigl\{(\mathbf{1}_{\mathbf{z}_1^\top \bm\omega > 0}, \ldots, \mathbf{1}_{\mathbf{z}_n^\top \bm\omega > 0}) : \bm\omega \in \mathcal{S}\bigr\}$ be the set of prediction patterns that models in $\mathcal{S}$ produce on $n$ test points. Since patterns can differ only at contested points, $|P(\mathcal{S})| \leq 2^{|\mathrm{Cont}(\mathcal{S})|}$.
The \emph{pattern diversity} $\mathrm{div}(P(\mathcal{S})) := \tfrac{2}{n\,|P(\mathcal{S})|^2} \sum_{i=1}^{n} N_i^+(|P(\mathcal{S})| - N_i^+)$ measures average pairwise disagreement, where $N_i^+$ is the number of patterns classifying sample $\mathbf{z}_i$ as positive. This is Def.~8 of \citet{semenova2023noise_path}, the average Hamming distance between patterns, with the double sum over pattern pairs collapsed per sample: for each $i$, exactly $2N_i^+(|P(\mathcal{S})|-N_i^+)$ ordered pairs of patterns disagree. By Prop.~\ref{prop:sparsification_consensus}, sparsification cannot enlarge $\mathrm{Cont}(\mathcal{S}_K)$, so it tightens the upper bound on $|P(\mathcal{S}_K)|$; empirically, we find that sparsification significantly reduces both the contested fraction and pattern diversity (\S\ref{sec:experiments:sparsification}). \looseness -1

\section{Experiments}
\label{sec:experiments}

\begin{figure}[t]
\centering
\includegraphics[width=1.00\linewidth]{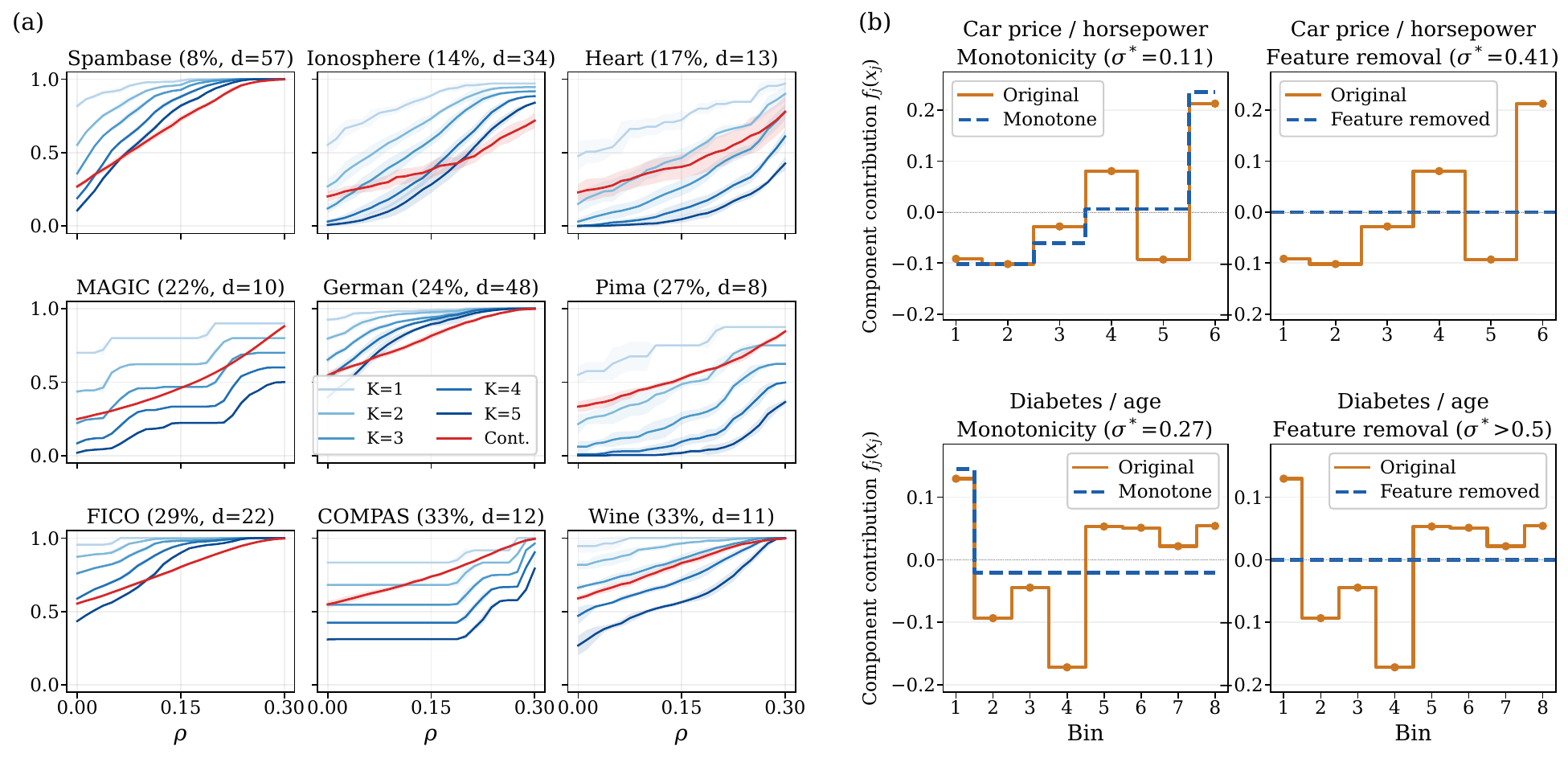}
\caption{\textbf{Label noise increases enforceability of simplification constraints across 11 datasets.} \textbf{(a)}~Nine classification datasets sorted by initial noise proxy ($1 - \text{test accuracy}$); blues show the fraction of enforceable $K$-subset drops for $K = 1, \ldots, 5$, red shows the fraction of contested test samples; bands are $\pm 1$ std across 5 folds. \textbf{(b)}~Squared-loss GAMs for car price prediction and diabetes under additive noise $\sigma$, showing component functions for
horsepower and age, respectively, annotated with the noise levels $\sigma^*$ at which monotonicity
and feature removal become enforceable. \looseness -1} %
\label{fig:pathway-contrast}
\end{figure}

From our results in \S\ref{sec:dynamics}, we expect that increasing label noise will make more constraints enforceable, for any geometric pathway, and that sparsification will raise consensus at every noise level. We test both of these predicted effects on 11 tabular datasets, including several from high-stakes domains such as criminal justice, lending, and healthcare. All experiments use $\lambda = 10^{-2}$, $\epsilon = 0.01$, and 5-fold cross-validation unless stated otherwise; the full setup is in App.~\ref{app:experiment-setup}.

\subsection{Label Noise Makes Many Constraints Enforceable in the Rashomon Set}

\label{sec:experiments:feasibility}

Thm.~\ref{thm:regression-dynamics} and Cor.~\ref{cor:classification-enforceable} predict that more interpretability constraints become enforceable as label noise increases. We test this with $\ell_2$-regularized logistic regression on 9 classification datasets, introducing uniform label noise with flip rate $\rho \in [0, 0.30]$, and squared-loss GAMs on 2 regression datasets, adding Gaussian noise $\sigma \in [0, 0.50]$. \looseness -1

Fig.~\ref{fig:pathway-contrast}(a) shows the fraction of feature subsets that can be dropped at a given noise level while remaining within the Hessian ellipsoid. A \emph{$K$-subset drop} sets $K$ feature coefficients to zero simultaneously, and we report the fraction of the evaluated size-$K$ subsets whose joint constraint is enforceable. Both simplicity (fraction of enforceable $K$-subset drops) and multiplicity (contested fraction) show a monotone increasing trend with $\rho$ across all 9 datasets, consistent with Cor.~\ref{cor:classification-enforceable}. Note that this increase in enforceability occurs even when the ellipsoid volume shrinks, as volume decreases monotonically with noise on 6 of the 9 classification datasets (App.~\ref{app:volume-trajectories}), reflecting the competing effects of noise. 
For some datasets, we observe an initial volume increase followed by a decrease as the effect of curvature ``catches up'' while tolerance saturates to its ultimate value of $\epsilon\log 2$.

For two regression GAMs, Fig.~\ref{fig:pathway-contrast}(b) shows how noise affects the enforceability of monotonicity and feature removal; in both cases, the weaker constraint, monotonicity, becomes enforceable first.

\subsection{Dropping Features Decreases Predictive Multiplicity}
\label{sec:experiments:sparsification}

\begin{figure}[t]
\centering
\includegraphics[width=0.70\linewidth]{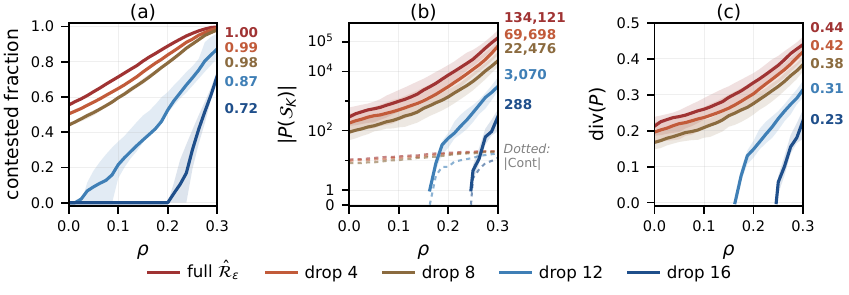}
\caption{\textbf{Sparsification reduces predictive multiplicity on FICO} ($d=22$), dropping from $K=22$ (full Rashomon set) to $K=6$ features. \textbf{(a)}~Contested fraction on 2,000 test points per fold, averaged over 5 folds. \textbf{(b)}~Exact pattern cardinality $|P(\mathcal{S}_K)|$; dotted lines show number of contested samples, $|\mathrm{Cont}|$. \textbf{(c)}~Pattern diversity. Panels (b--c) use subsets of 20 test points over 20 random seeds.  }
\label{fig:pattern-cardinality}
\end{figure}

From Prop.~\ref{prop:sparsification_consensus}, we expect that constraining the Rashomon set to sparser models will leave at most as many contested test points as the full set; indeed, in our FICO experiment, we find that dropping features significantly reduces disagreement. Fig.~\ref{fig:pattern-cardinality} shows this for FICO ($d = 22$) by exact enumeration of all $2^{|\mathrm{Cont}|}$ sign assignments on 20 test points. As features are dropped from $K = 22$ down to $K = 6$, all three metrics (contested fraction, pattern cardinality, and pattern diversity) decrease monotonically, and this ordering holds at every noise level. At $\rho = 0.3$, dropping 16 of the 22 features reduces the pattern cardinality from $134{,}121$ to $288$ and the pattern diversity from $0.44$ to $0.23$. This means that a practitioner who imposes sparsity constraints will not only obtain a simpler model but also reduce prediction disagreement across the remaining near-optimal models. 

\section{Discussion and Limitations}
\label{sec:discussion} 

Our insights into how the Rashomon set changes with label noise -- and the implications for practitioners -- are focused on linear and logistic regression and their fixed-basis GAM counterparts (Tab.~\ref{tab:analyzed-settings}). For these settings, we find two interesting and distinct geometric mechanisms by which noise impacts the availability of sparse or monotone models and the predictive multiplicity within the Rashomon set. Other losses and noise models may result in different dynamics, and thus different Rashomon set characteristics. Our framework extends naturally when the loss is twice differentiable with a positive-definite Hessian (as under strong convexity or ridge regularization) and when the expected noisy loss has a closed form (as with additive feature noise under squared loss).

Our results use the Hessian ellipsoid to represent the Rashomon set, defined with respect to the training loss. This representation is exact for squared loss and a second-order approximation for logistic loss; we provide worst-case bounds for the approximation in App.~\ref{app:experiments:bootstrap}. These bounds loosen under strong feature correlation and larger loss tolerances, though we find empirical precision remains high for standard loss tolerances. Extensions to other ellipsoidal approximations, e.g., volume-optimized ellipsoids \citep{zhong2023sparse_gams}, are a promising direction for future work, as our Rashomon reducibility cost becomes a better estimate with a better ellipsoid approximation of the Rashomon set.

\newpage

\section*{Acknowledgement}

This work was supported by the Office of Naval Research under Department of the Navy award N00014-26-1-2253; the National Institute on Drug Abuse of the National Institutes of Health under award R01DA054994; and the National Institute of Biomedical Imaging and Bioengineering under grant R01EB038719, as part of the NSF/NIH Smart Health and Biomedical Research in the Era of Artificial Intelligence and Advanced Data Science Program. This material is also based upon work supported by the National Science Foundation Graduate Research Fellowship Program under Grant No. DGE-2139754. Any opinions, findings, and conclusions or recommendations expressed in this material are those of the author(s) and do not necessarily reflect the views of the National Science Foundation.

\bibliographystyle{plainnat}
\bibliography{reference}

\newpage

\appendix

\section{Proofs of Thm.~\ref{thm:directional_bound}, Thm.~\ref{thm:constraint_feasibility} and Cor.~\ref{cor:monotonicity-cone}}\label{app:proof_general_constraints}

We restate and prove the three results of \S\ref{sec:framework} in the order they appear there: the directional bound of Thm.~\ref{thm:directional_bound}, the equality-constraint test of Thm.~\ref{thm:constraint_feasibility}, and the monotonicity cone test of Cor.~\ref{cor:monotonicity-cone}. All three work with the displacement $\mathbf{u} = \bm{\omega} - \wstar$ from $\wstar$, so that $\bm{\omega} \in \Rhat_\epsilon$ if and only if $\mathbf{u}^\top \Hmat\, \mathbf{u} \le 2\epsilon\,\Lcal(\wstar)$.

\begin{NoHyper}
\begingroup
\def\thetheorem{\ref{thm:directional_bound}}
\begin{theorem}[Directional bound]
\TheoremDirectionalBound
\end{theorem}
\addtocounter{theorem}{-1}
\endgroup
\end{NoHyper}

\begin{proof}
For any $\bm{v} \in \mathbb{R}^m$ with $\bm{v} \neq \mathbf{0}$ (for $\bm{v}=\mathbf{0}$, the bound is trivial, as we get $\mathbf{0} \leq \mathbf{0}$), applying Cauchy--Schwarz to $\Hmat^{-1/2}\bm{v}$ and $\Hmat^{1/2}\mathbf{u}$ gives
\[
    |\bm{v}^\top \mathbf{u}|^2 \;\le\; (\bm{v}^\top \Hmat^{-1}\bm{v})\,(\mathbf{u}^\top \Hmat\,\mathbf{u}) \;\le\; 2\epsilon\,\Lcal(\wstar)\,(\bm{v}^\top \Hmat^{-1}\bm{v}),
\]
which is the stated inequality, and equality requires $\mathbf{u}=c\Hmat^{-1}\bm v$. Choosing $c$ so that
$\mathbf{u}^\top\Hmat\mathbf{u}=2\epsilon\Lcal(\wstar)$ defines the two support points
\[
    \bm\omega_\pm := \wstar \pm
    \sqrt{\frac{2\epsilon\Lcal(\wstar)}{\bm v^\top\Hmat^{-1}\bm v}}
    \Hmat^{-1}\bm v.
\]
Both lie in $\Rhat_\epsilon$ by construction, and $\bm\omega_+$ maximizes while $\bm\omega_-$ minimizes
$\bm v^\top(\bm\omega-\wstar)$ over $\Rhat_\epsilon$, so both signs of the bound are attained.
\end{proof}

\begin{NoHyper}
\begingroup
\def\thetheorem{\ref{thm:constraint_feasibility}}
\begin{theorem}[Linear equality constraint enforceability]
\TheoremConstraintFeasibility
\end{theorem}
\addtocounter{theorem}{-1}
\endgroup
\end{NoHyper}

\begin{proof}
For any $\bm{\omega}$ that satisfies $\mathbf{A}\bm{\omega} = \mathbf{0}$ we get a displacement $\mathbf{u}$ with $\mathbf{A}\mathbf{u} = \mathbf{A}(\bm{\omega}-\wstar)= -\mathbf{A}\wstar$. Hence, $\Rhat_\epsilon \cap \{\mathbf{A}\bm{\omega} = \mathbf{0}\}$ is nonempty if and only if
\[
    \min_{\mathbf{u}:\,\mathbf{A}\mathbf{u} = -\mathbf{A}\wstar} \tfrac12\mathbf{u}^\top \Hmat\,\mathbf{u} \;\le\; \epsilon\,\Lcal(\wstar).
\]
This is a strictly convex quadratic program: minimize
$\tfrac12\mathbf{u}^\top\Hmat\mathbf{u}$ subject to
$\mathbf{A}\mathbf{u}=-\mathbf{A}\wstar$. Thus, the Lagrangian is
\[
    J(\mathbf u,\bm\mu)=\tfrac12\mathbf u^\top\Hmat\mathbf u
    +\bm\mu^\top(\mathbf A\mathbf u+\mathbf A\wstar).
\]
Differentiating with respect to $\mathbf u$ gives
$\Hmat\mathbf u+\mathbf A^\top\bm\mu=\mathbf0$, so
$\mathbf u^*=-\Hmat^{-1}\mathbf A^\top\bm\mu$.
For any nonzero vector $\mathbf a$, we have $\mathbf A^\top\mathbf a\ne0$ because $\mathbf A$ is full rank. Then
\[
    \mathbf a^\top\mathbf A\Hmat^{-1}\mathbf A^\top\mathbf a
    =(\mathbf A^\top\mathbf a)^\top\Hmat^{-1}(\mathbf A^\top\mathbf a)>0.
\]
Thus $\mathbf A\Hmat^{-1}\mathbf A^\top$ is positive definite and invertible.
Substituting $\mathbf u^*$ in the equation $\mathbf A\mathbf u=-\mathbf A\wstar$ gives $(\mathbf A\Hmat^{-1}\mathbf A^\top)\bm\mu=\mathbf A\wstar$, so we can solve for $\bm{\mu}$ as
\[
    \bm{\mu} \;=\; (\mathbf{A}\Hmat^{-1}\mathbf{A}^\top)^{-1}\mathbf{A}\wstar.
\]
Substituting $\mathbf{u}^*$ into the objective function gives
\[
\begin{aligned}
\frac12(\mathbf{u}^*)^\top \mathbf{H}\mathbf{u}^*
&=
\frac12 \left(-\mathbf{H}^{-1}\mathbf{A}^\top\boldsymbol{\mu}\right)^\top \mathbf{H} \left(-\mathbf{H}^{-1}\mathbf{A}^\top\boldsymbol{\mu}\right) \\
&=
\frac12 \boldsymbol{\mu}^\top \mathbf{A} \mathbf{H}^{-1} \mathbf{H} \mathbf{H}^{-1}\mathbf{A}^\top\boldsymbol{\mu} \\
&=
\frac12 \boldsymbol{\mu}^\top \mathbf{A}\mathbf{H}^{-1}\mathbf{A}^\top \boldsymbol{\mu},
\end{aligned}
\]
because $\Hmat^{-1}$ is symmetric. Since $\mathbf{A}\Hmat^{-1}\mathbf{A}^\top$
is symmetric positive definite, its inverse is also symmetric. Substituting
our expression for $\boldsymbol{\mu}$, we obtain
\[
\begin{aligned}
\frac12\boldsymbol{\mu}^\top\mathbf{A}\mathbf{H}^{-1}\mathbf{A}^\top\boldsymbol{\mu}
&=\frac12\left[\left(\mathbf{A}\mathbf{H}^{-1}\mathbf{A}^\top\right)^{-1}
    \mathbf{A}\boldsymbol{\omega}^*\right]^\top
    \left(\mathbf{A}\mathbf{H}^{-1}\mathbf{A}^\top\right)
    \left[\left(\mathbf{A}\mathbf{H}^{-1}\mathbf{A}^\top\right)^{-1}
    \mathbf{A}\boldsymbol{\omega}^*\right] \\
&=\frac12(\mathbf{A}\boldsymbol{\omega}^*)^\top
    \left(\mathbf{A}\mathbf{H}^{-1}\mathbf{A}^\top\right)^{-1}
    \left(\mathbf{A}\mathbf{H}^{-1}\mathbf{A}^\top\right)
    \left(\mathbf{A}\mathbf{H}^{-1}\mathbf{A}^\top\right)^{-1}
    (\mathbf{A}\boldsymbol{\omega}^*) \\
&=\frac12(\mathbf{A}\boldsymbol{\omega}^*)^\top
    \left(\mathbf{A}\mathbf{H}^{-1}\mathbf{A}^\top\right)^{-1}
    (\mathbf{A}\boldsymbol{\omega}^*) \\
&=\Delta_{\mathbf{A}}.
\end{aligned}
\]
Hence, we get enforceability if and only if $\Delta_\mathbf{A} \le \epsilon\,\Lcal(\wstar)$.
\end{proof}

We restate and prove Cor.~\ref{cor:monotonicity-cone} below.

Throughout this section, we use the following notation: for a GAM component $f_j$, let $I_j$ denote the index set of coefficients belonging to its basis block. We write $\Hmat_{jj} := \Hmat_{I_j,I_j}$, $\Hmat_{j,-j} := \Hmat_{I_j,I_j^c}$, and $\Hmat_{-j,-j} := \Hmat_{I_j^c,I_j^c}$. Similarly, $(\Hmat^{-1})_{jj}$ denotes the submatrix of $\Hmat^{-1}$ indexed by $I_j$.

\begin{corollary}[Monotonicity cone enforceability]\label{cor:monotonicity-cone}
Let $\mathbf{D}\in\mathbb{R}^{r\times B_j}$ define the monotonicity
constraints for the GAM component $f_j$ through
$\mathbf{D}\w_j\geq\mathbf{0}$, and let
$\mathcal{C}=\{\mathbf{u}\in\mathbb{R}^{B_j}:\mathbf{D}\mathbf{u}\geq\mathbf{0}\}$.
There exists a model in $\Rhat_\epsilon$ with monotone $f_j$ if and only if
\[
    \tfrac12\min_{\mathbf{u}\in\mathcal{C}}
    (\w_j^*-\mathbf{u})^\top
    \bigl[(\Hmat^{-1})_{jj}\bigr]^{-1}
    (\w_j^*-\mathbf{u})
    \leq\epsilon\,\Lcal(\wstar).
\]
\end{corollary}

\begin{proof}
By definition, $\mathcal{C}$ is the set of coefficient blocks that make $f_j$ monotone.

For fixed $\mathbf{u}\in\mathcal{C}$, minimize the quadratic loss increase over the remaining coefficients. Then minimize the resulting cost over $\mathbf{u}\in\mathcal{C}$.
Partition the Hessian as
\[
    \Hmat \;=\; \begin{pmatrix}\Hmat_{jj} & \Hmat_{j,-j}\\ \Hmat_{-j,j} & \Hmat_{-j,-j}\end{pmatrix},
\]
and similarly $\boldsymbol{\omega}=(\boldsymbol{\omega}_j,\boldsymbol{\omega}_{-j})$ and $\boldsymbol{\omega}^*=(\boldsymbol{\omega}_j^*,\boldsymbol{\omega}_{-j}^*)$. Fixing $\boldsymbol{\omega}_j=\mathbf{u}$, the quadratic loss increase is
\[
\frac12
\begin{pmatrix}
\mathbf{u}-\boldsymbol{\omega}_j^* \\
\boldsymbol{\omega}_{-j}-\boldsymbol{\omega}_{-j}^*
\end{pmatrix}^{\!\top}
\begin{pmatrix}
\Hmat_{jj} & \Hmat_{j,-j} \\
\Hmat_{-j,j} & \Hmat_{-j,-j}
\end{pmatrix}
\begin{pmatrix}
\mathbf{u}-\boldsymbol{\omega}_j^* \\
\boldsymbol{\omega}_{-j}-\boldsymbol{\omega}_{-j}^*
\end{pmatrix},
\]
which expands to
\[
\frac12(\mathbf{u}-\boldsymbol{\omega}_j^*)^\top \Hmat_{jj}(\mathbf{u}-\boldsymbol{\omega}_j^*)
+(\mathbf{u}-\boldsymbol{\omega}_j^*)^\top \Hmat_{j,-j}(\boldsymbol{\omega}_{-j}-\boldsymbol{\omega}_{-j}^*)
+\frac12(\boldsymbol{\omega}_{-j}-\boldsymbol{\omega}_{-j}^*)^\top
\Hmat_{-j,-j}(\boldsymbol{\omega}_{-j}-\boldsymbol{\omega}_{-j}^*).
\]
Since $\Hmat\succ0$, the principal block $\Hmat_{-j,-j}$ is positive definite. Differentiating with respect to $\boldsymbol{\omega}_{-j}$ and setting the gradient to zero gives
\[
\Hmat_{-j,j}(\mathbf{u}-\boldsymbol{\omega}_j^*)
+\Hmat_{-j,-j}(\boldsymbol{\omega}_{-j}-\boldsymbol{\omega}_{-j}^*)
=\mathbf{0},
\]
and hence
\[
\boldsymbol{\omega}_{-j}
=
\boldsymbol{\omega}_{-j}^*
-
\Hmat_{-j,-j}^{-1}\Hmat_{-j,j}
(\mathbf{u}-\boldsymbol{\omega}_j^*).
\]
Substituting this minimizer into the quadratic gives
\[
\begin{aligned}
&\frac12(\mathbf{u}-\boldsymbol{\omega}_j^*)^\top
\Hmat_{jj}(\mathbf{u}-\boldsymbol{\omega}_j^*)
-(\mathbf{u}-\boldsymbol{\omega}_j^*)^\top
\Hmat_{j,-j}\Hmat_{-j,-j}^{-1}\Hmat_{-j,j}
(\mathbf{u}-\boldsymbol{\omega}_j^*) \\
&\qquad
+\frac12(\mathbf{u}-\boldsymbol{\omega}_j^*)^\top
\Hmat_{j,-j}\Hmat_{-j,-j}^{-1}\Hmat_{-j,j}
(\mathbf{u}-\boldsymbol{\omega}_j^*) \\
&=
\frac12(\mathbf{u}-\boldsymbol{\omega}_j^*)^\top
\mathbf{S}(\mathbf{u}-\boldsymbol{\omega}_j^*),
\end{aligned}
\]
where
\[
\mathbf{S}
:=
\Hmat_{jj}
-
\Hmat_{j,-j}\Hmat_{-j,-j}^{-1}\Hmat_{-j,j}.
\]
To simplify this matrix, write the inverse Hessian as:
\[
    \Hmat^{-1}
    =
    \begin{pmatrix}
        (\Hmat^{-1})_{jj} & (\Hmat^{-1})_{j,-j} \\
        (\Hmat^{-1})_{-j,j} & (\Hmat^{-1})_{-j,-j}
    \end{pmatrix}.
\]
Two of the four equations in $\Hmat\Hmat^{-1}=\mathbf I$ give
\[
    \Hmat_{jj}(\Hmat^{-1})_{jj}
    +\Hmat_{j,-j}(\Hmat^{-1})_{-j,j}=\mathbf I,
    \qquad
    \Hmat_{-j,j}(\Hmat^{-1})_{jj}
    +\Hmat_{-j,-j}(\Hmat^{-1})_{-j,j}=\mathbf 0.
\]
Since $\Hmat_{-j,-j}$ is invertible, the second equation implies
\[
    (\Hmat^{-1})_{-j,j}
    =-\Hmat_{-j,-j}^{-1}\Hmat_{-j,j}(\Hmat^{-1})_{jj}.
\]
Substituting this into the first equation and factoring
$(\Hmat^{-1})_{jj}$ on the right gives
\[
    \left(\Hmat_{jj}
    -\Hmat_{j,-j}\Hmat_{-j,-j}^{-1}\Hmat_{-j,j}\right)
    (\Hmat^{-1})_{jj}
    =\mathbf I,
\]
so $\mathbf S(\Hmat^{-1})_{jj}=\mathbf I$. Because $\Hmat\succ0$,
its inverse and the principal block $(\Hmat^{-1})_{jj}$ are positive
definite. Therefore,
$\mathbf S=[(\Hmat^{-1})_{jj}]^{-1}$.

Now, we minimize this optimized cost over all $\mathbf{u}\in\mathcal{C}$ to obtain the least loss increase needed to
make $f_j$ monotone. For each fixed $\mathbf{u}\in\mathcal{C}$, the minimum loss increase after
optimizing the remaining coefficients is
\[
    \frac12(\boldsymbol{\omega}_j^*-\mathbf{u})^\top
    \left[(\Hmat^{-1})_{jj}\right]^{-1}
    (\boldsymbol{\omega}_j^*-\mathbf{u}).
\]
Since $\mathbf{S}\succ0$, this quadratic cost is coercive (that is, it tends to $+\infty$ as $\|\mathbf{u}\|_2\to\infty$), because
\[
    \frac12(\boldsymbol{\omega}_j^*-\mathbf{u})^\top
    \mathbf{S}(\boldsymbol{\omega}_j^*-\mathbf{u})
    \geq \frac{\lambda_{\min}(\mathbf{S})}{2}
    \|\boldsymbol{\omega}_j^*-\mathbf{u}\|_2^2
    \longrightarrow +\infty.
\]
Thus, the minimum is attained on the nonempty closed set $\mathcal{C}$, and the minimizer is unique because of strict convexity of the cost and convexity of $\mathcal{C}$.

Therefore, a monotone model exists in $\Rhat_\epsilon$
if and only if:
\[
    \tfrac12\min_{\mathbf{u} \in \mathcal{C}}\,(\w^*_j - \mathbf{u})^\top \bigl[(\Hmat^{-1})_{jj}\bigr]^{-1}(\w^*_j - \mathbf{u}) \;\leq\; \epsilon\,\Lcal(\wstar).
\]
\end{proof}

\section{Derivations for Tab.~\ref{tab:specializations}}\label{app:table-specializations}

We derive each row of Tab.~\ref{tab:specializations} from Thm.~\ref{thm:constraint_feasibility}. For equality constraints, the only calculation is to identify $\mathbf{A}\wstar$ and $\mathbf{A}\Hmat^{-1}\mathbf{A}^\top$.

Throughout this section, $\w\in\mathbb{R}^m$ is the full coefficient vector, $\wstar$ is its optimum, and $\Hmat$ is the Hessian defining $\Rhat_\epsilon$. For a set $S$ of coefficient indices, the selector matrix $\mathbf{E}_S\in\mathbb{R}^{m\times|S|}$ has as its columns the standard basis vectors indexed by $S$, so $\mathbf{E}_S^\top\w=\w_S$; in particular, $\mathbf{E}_S^\top\Hmat^{-1}\mathbf{E}_S=[\Hmat^{-1}]_{S,S}$.
For a GAM feature $j$, the block selector matrix $\mathbf{V}_j\in\mathbb{R}^{m\times B_j}$ is $\mathbf{E}_S$ with $S$ taken to be the indices of its coefficient block, so $\mathbf{V}_j^\top\w=\w_j$ and $\mathbf{V}_j^\top\Hmat^{-1}\mathbf{V}_j=[\Hmat^{-1}]_{j,j}$. A constraint on only block $j$ is given by a matrix $\mathbf{D}$ with $B_j$ columns acting on $\w_j$, and can be written as $\mathbf{A}=\mathbf{D}\mathbf{V}_j^\top$, so that $\mathbf{A}\w=\mathbf{D}\w_j$.

\paragraph{Reparametrizing a block.} Which $\mathbf{D}$ encodes monotonicity depends on how the block is written. With bin indicators, $\omega_{j,k}$ is the height of $f_j$ on bin $k$ and $\mathbf{D}$ takes successive differences. Writing the same component function with right-sided indicators $\mathbf{1}_{x_j\ge c_k}$ instead makes the coefficients the jumps of $f_j$, so monotonicity becomes the sign constraint $\w_j\ge\mathbf{0}$, the case $\mathbf{D}=\I$ of Cor.~\ref{cor:monotonicity-cone}. The two parametrizations span the same component functions, but they are related by an invertible difference map, and $\tfrac{\lambda}{2}\|\w\|_2^2$ is not invariant under it. They therefore give different optima, different Hessians, and different Rashomon sets, so the two are not interchangeable; we use bin indicators throughout. A further obstacle to the right-sided form is that $\mathbf{1}_{x_j\ge c_1}$ with $c_1=\min_i x_{ij}$ is constant, hence identically zero once centered, so that coefficient cannot be standardized and must be dropped.

\paragraph{Dropping a single feature.}
For a linear or logistic model, dropping feature $j$ imposes $\omega_j=0$, hence $\mathbf{A}=\mathbf{e}_j^\top$. Then
\[
    \mathbf{A}\wstar=\omega_j^*,
    \qquad
    \mathbf{A}\Hmat^{-1}\mathbf{A}^\top=[\Hmat^{-1}]_{j,j}.
\]
Thm.~\ref{thm:constraint_feasibility} gives
\[
    \Delta_j
    =
    \tfrac12(\omega_j^*)^2/[\Hmat^{-1}]_{j,j}.
\]

\paragraph{Dropping a subset.}
Dropping a subset $S$ has the constraint $\w_S=\mathbf{0}$, so $\mathbf{A}=\mathbf{E}_S^\top$.
Left multiplication by $\mathbf E_S^\top$ selects the rows indexed by $S$,
and right multiplication by $\mathbf E_S$ selects the respective columns. Thus
\[
    \mathbf{A}\wstar=\w_S^*,
    \qquad
    \mathbf{A}\Hmat^{-1}\mathbf{A}^\top
    =
    \mathbf{E}_S^\top\Hmat^{-1}\mathbf{E}_S
    =
    [\Hmat^{-1}]_{S,S},
\]
which yields
\[
    \Delta_S
    =
    \tfrac12(\w_S^*)^\top\bigl[[\Hmat^{-1}]_{S,S}\bigr]^{-1}\w_S^*.
\]

Dropping a single feature is the special case $S=\{j\}$, which gives 
$\Delta_j=\tfrac12(\omega_j^*)^2/[\Hmat^{-1}]_{jj}$, as above.
For a fixed-basis GAM, dropping feature $j$ is the case where $S$ is its coefficient block, so $\mathbf{E}_S=\mathbf{V}_j$ and $[\Hmat^{-1}]_{S,S}=[\Hmat^{-1}]_{j,j}$.

\paragraph{Merging bins or flattening.}
Our GAM basis functions are bin indicators, so $\omega_{j,k}$ is the height of $f_j$ on bin $k$ (up to a constant shared across the block). Merging two adjacent bins $k$ and $k+1$ means giving them the same height, $\omega_{j,k}-\omega_{j, k+1} = 0$, and flattening a range of bins simply imposes this constraint on every adjacent pair in that range. If we stack these equations as rows, we obtain a matrix $\mathbf{D}$ with $B_j$ columns.
The constraint is $\mathbf{D}\w_j=\mathbf{0}$, so $\mathbf{A}=\mathbf{D}\mathbf{V}_j^\top$. Therefore
\[
    \mathbf{A}\wstar=\mathbf{D}\w_j^*,
    \qquad
    \mathbf{A}\Hmat^{-1}\mathbf{A}^\top
    =
    \mathbf{D}[\Hmat^{-1}]_{j,j}\mathbf{D}^\top,
\]
which gives
\[
    \Delta_{\mathbf{A}}
    =
    \tfrac12(\mathbf{D}\w_j^*)^\top
    \bigl[\mathbf{D}[\Hmat^{-1}]_{j,j}\mathbf{D}^\top\bigr]^{-1}
    (\mathbf{D}\w_j^*).
\]
The inverse exists because distinct rows of this form are linearly independent. For other choices of $\mathbf{D}$, we remove any dependent rows.

For example, suppose
\[
\w
=
(\omega_0,\w_1,\w_2),
\qquad
\w_1=
\begin{pmatrix}
a_1\\a_2\\a_3
\end{pmatrix},
\qquad
\w_2=
\begin{pmatrix}
b_1\\b_2\\b_3\\b_4
\end{pmatrix}.
\]
The blocks may have different sizes. If we constrain block 2, the selector
$\mathbf{V}_2^\top$ extracts that block from the full coefficient vector:
\[
\mathbf{V}_2^\top\w
=
\w_2.
\]
In this case,
\[
\mathbf{V}_2^\top
=
\begin{pmatrix}
0&0&0&0&1&0&0&0\\
0&0&0&0&0&1&0&0\\
0&0&0&0&0&0&1&0\\
0&0&0&0&0&0&0&1
\end{pmatrix}.
\]
If we want to merge bins 2 and 3 of block 2, take
\[
\mathbf{D}
=
\begin{pmatrix}
0&1&-1&0
\end{pmatrix},
\]
so that
\[
\mathbf{D}\mathbf{V}_2^\top\w
=
\mathbf{D}\w_2
=
b_2-b_3.
\]
Thus the full constraint matrix is
\[
\mathbf{A}
=
\mathbf{D}\mathbf{V}_2^\top,
\]
and $\mathbf{A}\w=0$ enforces $b_2=b_3$ while leaving block 1 unconstrained.

If instead we constrain block 1, we use a different selector $\mathbf{V}_1^\top$ and a $\mathbf{D}$ with three columns, matching the size of $\w_1$.

\paragraph{Monotonicity.}
Requiring $f_j$ to be nondecreasing means that each bin's height must be at least that of the bin before it, so we need $\omega_{j,k+1} - \omega_{j,k} \geq 0$. Once again, stacking these equations as the rows of $\mathbf{D}$ gives the constraint $\mathbf{D} \w_j \geq \mathbf{0}$, or equivalently $\w_j \in \mathcal{C}$, where $\mathcal{C} = \{\mathbf{u}:\mathbf{D}\mathbf{u}\geq\mathbf{0}\}$ is a convex cone (if we instead want a nonincreasing $f_j$, flip the signs).
This is an inequality, so Thm.~\ref{thm:constraint_feasibility} does not apply directly, and we will minimize in two steps instead.
First, fix $\w_j = \mathbf{u}$ and let all other coefficients adjust to minimize the quadratic loss increase, which gives
\[
    \tfrac12(\w_j^*-\mathbf{u})^\top\bigl[(\Hmat^{-1})_{j,j}\bigr]^{-1}(\w_j^*-\mathbf{u}).
\]
Then, minimizing over $\mathbf{u} \in \mathcal{C}$ gives
\[
\Delta_{\mathbf{A}} = 
\tfrac12\min_{\mathbf{u}\in\mathcal{C}}
(\w_j^*-\mathbf{u})^\top
\bigl[(\Hmat^{-1})_{j,j}\bigr]^{-1}
(\w_j^*-\mathbf{u}),
\]
thus a monotone $f_j$ exists in $\Rhat_\epsilon$ if and only if $\Delta_{\mathbf{A}} \leq \epsilon\,\Lcal(\wstar)$. Cor.~\ref{cor:monotonicity-cone} in App.~\ref{app:proof_general_constraints} gives the full projection argument. Also, since $\mathbf{0} \in \mathcal{C}$, this cost is bounded above by the cost to drop a GAM block.

\paragraph{Contested predictions.}
For classification, a model lies on the decision boundary of a sample with feature vector $\mathbf{z}\neq\mathbf0$ when its logit there is zero, $\mathbf{z}^\top \w = 0$.
Using this as the constraint and taking $\mathbf{A}=\mathbf{z}^\top$ gives
\[
    \mathbf{A}\wstar=\mathbf{z}^\top\wstar,
    \qquad
    \mathbf{A}\Hmat^{-1}\mathbf{A}^\top=\mathbf{z}^\top\Hmat^{-1}\mathbf{z},
\]
and hence
\[
    \Delta_\mathbf{z}
    =
    \tfrac12(\mathbf{z}^\top\wstar)^2/(\mathbf{z}^\top\Hmat^{-1}\mathbf{z}).
\]
By Thm.~\ref{thm:constraint_feasibility}, some model in $\Rhat_\epsilon$ has logit zero at $\mathbf{z}$ exactly when $\Delta_\mathbf{z}\leq \epsilon\,\Lcal(\wstar)$, which is necessary for the sample to be contested and sufficient if the inequality is strict.
If $\mathbf z=\mathbf0$, every model has logit zero, so the prediction band is $\{ 0\}$ and the set is in consensus.

\section{Proof of Thm.~\ref{thm:consensus-test}}\label{app:consensus-test}

We restate and prove Thm.~\ref{thm:consensus-test} below, then show why the converse needs a strict inequality.

\begin{NoHyper}
\begingroup
\def\thetheorem{\ref{thm:consensus-test}}
\begin{theorem}[Consensus test]
\TheoremConsensusTest
\end{theorem}
\addtocounter{theorem}{-1}
\endgroup
\end{NoHyper}

\begin{proof}
Recall that a model $\bm{\omega}$ assigns sample $i$ the label $\mathbf{1}_{\mathbf{z}_i^\top\bm{\omega}>0}$. Write $\xi_i^*=\mathbf{z}_i^\top\wstar$ for the logit the ERM assigns to sample $i$, which is $\mathbf{x}_i^\top\wstar$ for linear and logistic models, and write $r_i=\sqrt{2\epsilon\,\Lcal(\wstar)\,\mathbf{z}_i^\top\Hmat^{-1}\mathbf{z}_i}$ for the half-width of the prediction band at $\mathbf{z}_i$. Since $\lambda>0$ we have $\Hmat\succ0$, so $\mathbf{z}_i^\top\Hmat^{-1}\mathbf{z}_i>0$ for $\mathbf{z}_i\neq\mathbf{0}$ and hence $r_i>0$. Squaring both sides,
\[
    \Delta_i\le\epsilon\,\Lcal(\wstar)
    \iff (\xi_i^*)^2\le 2\epsilon\,\Lcal(\wstar)\,\mathbf{z}_i^\top\Hmat^{-1}\mathbf{z}_i=r_i^2
    \iff |\xi_i^*|\le r_i,
\]
and likewise $\Delta_i<\epsilon\,\Lcal(\wstar)\iff|\xi_i^*|<r_i$.

If we apply Thm.~\ref{thm:directional_bound} with $\bm{v}=\mathbf{z}_i$, every $\bm{\omega}\in\Rhat_\epsilon$ satisfies $\mathbf{z}_i^\top\bm{\omega}\in[\xi_i^*-r_i,\,\xi_i^*+r_i]$ and both endpoints are attained. Because $\Rhat_\epsilon$ is convex and $\bm{\omega}\mapsto\mathbf{z}_i^\top\bm{\omega}$ is linear, the set of attainable logits is an interval; with both endpoints attained, it is exactly $[\xi_i^*-r_i,\,\xi_i^*+r_i]$.

Suppose the Rashomon set is not in consensus on sample $i$. Then there are $\bm{\omega}^{(1)},\bm{\omega}^{(2)}\in\Rhat_\epsilon$ with $\mathbf{z}_i^\top\bm{\omega}^{(1)}>0\ge\mathbf{z}_i^\top\bm{\omega}^{(2)}$. Both logits lie in $[\xi_i^*-r_i,\,\xi_i^*+r_i]$, so $\xi_i^*+r_i>0$ and $\xi_i^*-r_i\le0$, that is, $-r_i<\xi_i^*\le r_i$. Hence $|\xi_i^*|\le r_i$, which gives $\Delta_i\le\epsilon\,\Lcal(\wstar)$.

Conversely, suppose $\Delta_i<\epsilon\,\Lcal(\wstar)$, so $|\xi_i^*|<r_i$ and therefore $\xi_i^*-r_i<0<\xi_i^*+r_i$. The logit $\xi_i^*+r_i$ is attained by some model in $\Rhat_\epsilon$ and is positive, and the logit $\xi_i^*-r_i$ is attained by some model in $\Rhat_\epsilon$ and is negative. These two models assign sample $i$ different labels, so the Rashomon set is not in consensus on it.
\end{proof}

The strict inequality in the converse cannot be relaxed. If $\Delta_i=\epsilon\,\Lcal(\wstar)$ with $\xi_i^*=-r_i$, the attainable logits are exactly $[-2r_i,\,0]$, so every model in $\Rhat_\epsilon$ assigns sample $i$ the negative label and the set is in consensus, even though $\Delta_i\le\epsilon\,\Lcal(\wstar)$.

\section{Proof of Thm.~\ref{thm:regression-dynamics}}\label{app:regression-dynamics}
We restate and prove Thm.~\ref{thm:regression-dynamics}, then give expressions for the expected constraint cost and optimal loss when fitting individual noisy datasets (Prop.~\ref{prop:expected_cost_loss_noise}). We then examine their ratio as noise increases and its dependence on sample size.

\begin{NoHyper}
\begingroup
\def\thetheorem{\ref{thm:regression-dynamics}}
\begin{theorem}[Regression dynamics]
\TheoremRegressionDynamics
\end{theorem}
\addtocounter{theorem}{-1}
\endgroup
\end{NoHyper}

\begin{proof}
\textit{(i)} Since $\E\boldsymbol\chi=\mathbf0$ and
$\E\|\boldsymbol\chi\|_2^2=n\sigma^2$, expanding the squared loss gives
\[
\begin{aligned}
    \E\|\y-\X\bm\omega+\boldsymbol\chi\|_2^2
    &=\|\y-\X\bm\omega\|_2^2
      +2(\y-\X\bm\omega)^\top\E\boldsymbol\chi
      +\E\|\boldsymbol\chi\|_2^2\\
    &=\|\y-\X\bm\omega\|_2^2+n\sigma^2.
\end{aligned}
\]
The ridge penalty does not depend on the noise, so
\[
    \overline{\Lcal}_\sigma(\bm\omega)
    =\Lcal(\bm\omega)+\frac{\sigma^2}{2}.
\]
The added term is constant in $\bm\omega$, leaving the optimizer $\wstar$ and Hessian $\Hmat$ unchanged. Since $\Delta_{\mathbf A}$ depends only on $\wstar$, $\Hmat$, and the fixed constraint matrix $\mathbf A$, it is also independent of $\sigma$.

\textit{(ii)} The squared-loss objective is quadratic, so its expansion at $\wstar$ is exact:
\[
    \Lcal(\bm\omega)-\Lcal(\wstar)
    =\frac12(\bm\omega-\wstar)^\top\Hmat(\bm\omega-\wstar).
\]
Using part (i), the defining condition for the exact Rashomon set becomes
\[
\begin{aligned}
    \overline{\Lcal}_\sigma(\bm\omega)
    &\leq(1+\epsilon)\overline{\Lcal}_\sigma(\wstar)\\
    &\iff
    \frac12(\bm\omega-\wstar)^\top\Hmat(\bm\omega-\wstar)
    \leq\epsilon\Lcal(\wstar)+\frac{\epsilon\sigma^2}{2}.
\end{aligned}
\]
This gives the ellipsoid (as stated). Its center and Hessian are fixed, while the right-hand side increases with $\sigma$. It follows that $\Rcal_\epsilon(\sigma_1)\subseteq\Rcal_\epsilon(\sigma_2)$ whenever $0\leq\sigma_1\leq\sigma_2$, with fixed axis directions determined by $\Hmat$: the Rashomon set expands as noise increases.

\textit{(iii)} By part (ii), the exact Rashomon set equals its Hessian ellipsoid. Thm.~\ref{thm:constraint_feasibility} therefore gives
\[
\begin{aligned}
    \Rcal_\epsilon(\sigma)\cap\{\bm\omega:\mathbf A\bm\omega=\mathbf0\}
    \neq\varnothing
    &\iff\Delta_{\mathbf A}\leq\epsilon\Lcal(\wstar)+\frac{\epsilon\sigma^2}{2}\\
    &\iff\sigma^2\geq2\left(\frac{\Delta_{\mathbf A}}{\epsilon}-\Lcal(\wstar)\right).
\end{aligned}
\]
Since $\sigma\geq0$, this is equivalent to $\sigma\geq\sigma^*_{\mathbf A}$ with the stated threshold. If $\Delta_{\mathbf A}\leq\epsilon\Lcal(\wstar)$, the threshold is zero. Otherwise, the positive square root gives the first enforceable noise level. In either case, $\sigma^*_{\mathbf A}$ is finite, so every fixed constraint of this form eventually becomes enforceable.
\end{proof}

\begin{proposition}[Expected cost and loss under noise]
\label{prop:expected_cost_loss_noise}
Fix $n,m,k,\X$, a matrix $\mathbf{A}$ with full row rank, and $\lambda>0$.
For noisy labels $\y(\sigma)=\y(0)+\boldsymbol\varepsilon$
with $\boldsymbol\varepsilon\sim\mathcal{N}(\mathbf{0},\sigma^2\I_n)$,
we have that
\[
    \E[\Delta_\mathbf{A}(\sigma)]
    =\Delta_\mathbf{A}(0)+\frac{\sigma^2}{2n}C_\Delta,
\]
and
\[
    \E[\Lcal(\wstar(\sigma))]
    =\Lcal(\wstar(0))+\sigma^2C_\Lcal,
\]
where, writing $\mathbf{M}=\mathbf{A}\Hmat^{-1}\mathbf{A}^\top$,
\[
    C_\Delta:=\operatorname{tr}\bigl(\mathbf{M}^{-1}\mathbf{A}\Hmat^{-1}
    \hat\Sigma\Hmat^{-1}\mathbf{A}^\top\bigr),
    \qquad
    C_\Lcal:=\tfrac12\Bigl(1-\tfrac1n
    \operatorname{tr}(\hat\Sigma\Hmat^{-1})\Bigr).
\]
\end{proposition}

\begin{proof}
Write $\Hmat=\hat\Sigma+\lambda\I$.
The ridge normal equations give
\[
    \Hmat\wstar(\sigma)
    =\frac1n\X^\top(\mathbf y(0)+\bm\varepsilon)
    =\Hmat\wstar(0)+\frac1n\X^\top\bm\varepsilon,
\]
so
\[
    \wstar(\sigma)
    =\wstar(0)+\frac1n\Hmat^{-1}\X^\top\bm{\varepsilon}.
\]
Recall $\mathbf{M}=\mathbf{A}\Hmat^{-1}\mathbf{A}^\top$ from the statement; it is
positive definite because $\mathbf{A}$ has full row rank.
For any fixed matrix $B$ of the appropriate dimension,
\[
    \E[\bm\varepsilon^\top B\bm\varepsilon]
    =\operatorname{tr}\!\left(B\E[\bm\varepsilon\bm\varepsilon^\top]\right)
    =\sigma^2\operatorname{tr}(B).
\]
Expanding the quadratic cost, the cross term vanishes because
$\E\bm\varepsilon=\mathbf0$; the remaining quadratic term is evaluated
using this identity. Thus
\[
\begin{aligned}
    \E[\Delta_\mathbf{A}(\sigma)]
    &=\Delta_\mathbf{A}(0)+\frac{\sigma^2}{2n^2}
    \operatorname{tr}\!\left(\mathbf{M}^{-1}\mathbf{A}\Hmat^{-1}
    \X^\top\X\Hmat^{-1}\mathbf{A}^\top\right).
\end{aligned}
\]
Since $\X^\top\X=n\hat\Sigma$, this is
$\E[\Delta_\mathbf{A}(\sigma)] = \Delta_\mathbf{A}(0) + \frac{\sigma^2}{2n} C_\Delta$
with $C_\Delta$ as defined in the statement.

Expanding the ridge objective gives
\[
    \Lcal(\bm\omega)
    =\frac{\|\mathbf y(\sigma)\|_2^2}{2n}
     -\frac1n\mathbf y(\sigma)^\top\X\bm\omega
     +\tfrac12\bm\omega^\top\Hmat\bm\omega.
\]
At the optimum, the normal equations make the middle term equal to
$-\wstar(\sigma)^\top\Hmat\wstar(\sigma)$, giving
\[
    \Lcal(\wstar(\sigma))
    =\frac{\|\y(0)+\bm{\varepsilon}\|_2^2}{2n}
    -\frac12\wstar(\sigma)^\top\Hmat\wstar(\sigma).
\]
Using $\E[\bm{\varepsilon}]=\mathbf{0}$ and
$\E[\bm{\varepsilon}\bm{\varepsilon}^\top]=\sigma^2\I$,
\[
\E\|\y(0)+\bm{\varepsilon}\|_2^2
=
\|\y(0)\|_2^2+n\sigma^2,
\]
and, from
$\wstar(\sigma)=\wstar(0)+\frac1n\Hmat^{-1}\X^\top\bm{\varepsilon}$,
\[
\E[\wstar(\sigma)^\top\Hmat\wstar(\sigma)]
=
\wstar(0)^\top\Hmat\wstar(0)
+\frac{\sigma^2}{n}\operatorname{tr}(\hat\Sigma\Hmat^{-1}),
\]
we get 
\[
\begin{aligned}
    \E[\Lcal(\wstar(\sigma))]
    &=\Lcal(\wstar(0))+\frac{\sigma^2}{2}
    \left(1-\frac1n\operatorname{tr}(\hat\Sigma\Hmat^{-1})\right).
\end{aligned}
\]
This is $\E[\Lcal(\wstar(\sigma))] = \Lcal(\wstar(0)) + \sigma^2 C_{\Lcal}$
with $C_\Lcal$ as defined in the statement.

\end{proof}

\paragraph{Further behavior on individual noisy datasets.}
The proposition above gives the expectation formulas for fixed $n$ and $\sigma$. Two further consequences are: the limiting behavior as $\sigma\to\infty$ for fixed $n$, and the behavior of this limit as we also take $n\to\infty$.

Let $\nu_1,\ldots,\nu_m\geq0$ be the eigenvalues of $\hat\Sigma$. Since
$\lambda>0$,
\[
    \operatorname{tr}(\hat\Sigma\Hmat^{-1})
    =\sum_{j=1}^m\frac{\nu_j}{\nu_j+\lambda}<n.
\]
Indeed, at most $n$ terms are nonzero, and each is less than $1$.
Thus $C_{\Lcal}>0$.

Using $\mathbf{M}$ from above, define $\mathbf{N} :=\mathbf{A}\Hmat^{-1}\hat\Sigma\Hmat^{-1}\mathbf{A}^\top$.
By cyclicity of the trace,
\[
    C_\Delta=\operatorname{tr}(\mathbf M^{-1}\mathbf N)
    =\operatorname{tr}(\mathbf M^{-1/2}\mathbf N\mathbf M^{-1/2}).
\]
The matrix inside the last trace is positive semidefinite, so its trace
is nonnegative and vanishes exactly when $\mathbf N=\mathbf0$.

Since
\[
    \mathbf{N} =\frac1n (\X\Hmat^{-1}\mathbf{A}^\top)^\top (\X\Hmat^{-1}\mathbf{A}^\top),
\]
this occurs exactly when $\X\Hmat^{-1}\mathbf{A}^\top=\mathbf{0}$.
Since $\Hmat=\hat\Sigma+\lambda\I$, these matrices share an eigenbasis.
The eigenvalues of $\hat\Sigma\Hmat^{-1}$ are $\nu_j/(\nu_j+\lambda)$,
which vanish exactly when $\nu_j=0$, so $\hat\Sigma\Hmat^{-1}$ and
$\hat\Sigma$ have the same null space. Also,
$\mathbf v^\top\hat\Sigma\mathbf v=\|\X\mathbf v\|_2^2/n$ shows that
$\X$ and $\hat\Sigma$ have the same null space. Therefore,
\[
\begin{aligned}
    C_\Delta=0
    &\iff \hat\Sigma\Hmat^{-1}\mathbf{A}^\top=\mathbf{0}\\
    &\iff \hat\Sigma\mathbf{A}^\top=\mathbf{0}
    \iff \mathbf{A}\X^\top=\mathbf{0}.
\end{aligned}
\]

For fixed $n$ and $\epsilon>0$, the two expectation identities give
\[
\begin{aligned}
    \lim_{\sigma\to\infty} \frac{\E[\Delta_\mathbf{A}(\sigma)]}
    {\epsilon\,\E[\Lcal(\wstar(\sigma))]}
    &=\lim_{\sigma\to\infty} \frac{\Delta_\mathbf{A}(0)/\sigma^2+C_\Delta/(2n)} {\epsilon\Lcal(\wstar(0))/\sigma^2+\epsilon C_{\Lcal}}\\
    &=\frac{C_\Delta}{2\epsilon nC_{\Lcal}}.
\end{aligned}
\]
The limit is positive exactly when $\mathbf{A} \X^ \top \neq \mathbf{0}$. 
This is a ratio of expectations, so it describes the average cost and tolerance rather than any single noisy dataset. In particular, unlike Thm.~\ref{thm:regression-dynamics}, it does not imply that every constraint eventually becomes enforceable when fitting individual noisy datasets: for a given dataset, $\Delta_\mathbf{A}(\sigma)$ can exceed $\epsilon\Lcal(\wstar(\sigma))$ even at large $\sigma$.

We next study what happens to this limiting behavior as the sample size $n$ grows. Write $C_\Delta(n)$ and $C_{\Lcal}(n)$ to denote the dependence on $n$, and keep $m,k,\mathbf{A},\lambda$, and $\epsilon$ fixed, and suppose
\[
    \hat\Sigma_n=\X^\top\X/n\to\Sigma\succ0
    \qquad\text{as }n\to\infty.
\]
Then
$\Hmat_n=\hat\Sigma_n+\lambda\I\to\Sigma+\lambda\I$, so
\[
    C_{\Lcal}(n)\to\frac12,
    \qquad
    C_\Delta(n)\to C_\Delta^*>0,
\]
where
\[
    C_\Delta^* =
    \operatorname{tr}\!\left(
    \bigl[\mathbf{A}(\Sigma+\lambda\I)^{-1}\mathbf{A}^\top\bigr]^{-1}
    \mathbf{A}(\Sigma+\lambda\I)^{-1}\Sigma
    (\Sigma+\lambda\I)^{-1}\mathbf{A}^\top
    \right).
\]
The first convergence follows from
\[
    0\leq\tfrac12-C_{\Lcal}(n)
    =\frac{\operatorname{tr}(\hat\Sigma_n\Hmat_n^{-1})}{2n}
    \leq\frac{m}{2n}\to0,
\]
since each eigenvalue $\nu_j/(\nu_j+\lambda)$ is less than one.
The second follows by continuity of the matrices that form $C_\Delta(n)$, and its
limit is strictly positive because $\Sigma\succ0$ makes
$(\Sigma+\lambda\I)^{-1}\Sigma(\Sigma+\lambda\I)^{-1}$ positive definite, and
$\mathbf{A}$ has full row rank, so the trace is strictly positive.
Therefore, after taking the limit in noise for each fixed $n$,
\[
    \frac{C_\Delta}{2\epsilon nC_{\Lcal}}
    \sim\frac{C_\Delta^*}{\epsilon n}
    =\Theta(1/n) 
\]
as $n \to \infty$, where $a_n\sim b_n$ means $a_n/b_n\to1$.

\section{Proof of Thm.~\ref{thm:classification-dynamics} and its Corollaries}\label{app:classification-dynamics}

We restate and prove Thm.~\ref{thm:classification-dynamics}, Cor.~\ref{cor:classification-volume} and Cor.~\ref{cor:classification-enforceable} below. We write $\mathbf{A}\preceq\mathbf{B}$ when $\mathbf{B}-\mathbf{A}$ is positive semidefinite.

\paragraph{Shared setup.}
Let $\bm{c}=\X^\top(2\y-\mathbf{1})/n$.
Flipping a label changes the logistic loss by $(2y-1)\xi$, because for one sample $\phi(\xi,1-y)-\phi(\xi,y) = \bigl[\log(1+e^\xi)-(1-y)\xi\bigr] - \bigl[\log(1+e^\xi)-y\xi\bigr] = (2y-1)\xi$. Hence
\[
\begin{aligned}
\Lcal_\rho(\w)
&= \Lcal_0(\w) + \frac{\rho}{n}\sum_{i=1}^n (2y_i-1)\xi_i \\
&= \Lcal_0(\w) + \rho\,\bm{c}^\top\w.
\end{aligned}
\]
Define the stationarity map $F$. Then the optimizer satisfies the stationarity condition:
\[
F(\w,\rho):=\nabla\Lcal_0(\w)+\rho\,\bm{c},
\qquad
F(\wstar(\rho),\rho)=\mathbf{0}.
\]
This map is continuously differentiable. Its Jacobian with respect to
$\w$ at that point is
\[
    \nabla_{\w}F(\wstar(\rho),\rho)
    =\Hmat(\rho)\succeq\lambda\I\succ0,
\]
so it is invertible. Therefore, the implicit function theorem gives a
local continuously differentiable function of $\rho$ solving
$F(\w,\rho)=\mathbf{0}$. Since $\Lcal_\rho$ is strictly
convex, it has a unique stationary point.
Thus, this local function agrees with $\wstar(\rho)$. Differentiating
the stationarity equation with respect to $\rho$ gives
\[
\Hmat(\rho)\frac{d\wstar}{d\rho}+\bm{c}=\mathbf{0}.
\]
Thus
\[
\frac{d\wstar}{d\rho}=-\Hmat(\rho)^{-1}\bm{c}.
\]
Since every eigenvalue of $\Hmat(\rho)$ is at least $\lambda$,
every eigenvalue of its inverse is at most $1/\lambda$. Hence,
\[
    \left\|\frac{d\wstar}{d\rho}\right\|_2
    \leq\frac{\|\bm{c}\|_2}{\lambda_{\min}(\Hmat(\rho))}
    \leq\frac{\|\bm{c}\|_2}{\lambda}.
\]
Write $\Hmat_\infty:=\tfrac14\hat\Sigma+\lambda\I$ and $v(\rho):=\Lcal_\rho(\wstar(\rho))$
for the limiting curvature and the optimal loss; all three proofs use them.

\begin{NoHyper}
\begingroup
\def\thetheorem{\ref{thm:classification-dynamics}}
\begin{theorem}[Classification dynamics]
\TheoremClassificationDynamics
\end{theorem}
\addtocounter{theorem}{-1}
\endgroup
\end{NoHyper}

\begin{proof}
\textit{(i)} We first show that the optimizer approaches zero. At $\rho=1/2$, the per-sample loss is
\[
    \frac12\phi(\xi,y)+\frac12\phi(\xi,1-y)
    =\log(1+e^\xi)-\frac12\xi,
\]
Write this loss as $g(\xi)$. Its derivatives are
\[
    g'(\xi)=\expit(\xi)-\frac12,
    \qquad
    g''(\xi)=\expit(\xi)(1-\expit(\xi))>0.
\]
Thus $g$ is strictly convex, and since $g'(0)=0$, its unique minimum is
at $\xi=0$.

Setting $\w=\mathbf{0}$ makes every sample logit $\xi_i$ equal to zero,
so every sample reaches this minimum at the same time. Then, the ridge penalty makes the zero vector the unique minimizer of the full objective:
for any $\w\neq\mathbf{0}$,
\[
    \Lcal_{1/2}(\w)
    \geq \log 2+\frac{\lambda}{2}\|\w\|_2^2
    > \log 2
    = \Lcal_{1/2}(\mathbf{0}).
\]
Therefore, $\wstar(1/2)=\mathbf{0}$.

The optimizer path $\wstar(\rho)$ is continuously differentiable, so the
fundamental theorem of calculus gives
\[
    \wstar(\rho)-\wstar(1/2)
    =-\int_{\rho}^{1/2}\frac{d\wstar}{dt}\,dt.
\]
Taking norms and applying the triangle inequality for vector-valued
integrals gives
\[
    \|\wstar(\rho)-\wstar(1/2)\|_2
    \leq \int_{\rho}^{1/2}
        \left\|\frac{d\wstar}{dt}\right\|_2\,dt.
\]
The derivative bound established above holds uniformly for every
$t\in[\rho,\tfrac12]$, so integrating that bound over this interval gives
\[
    \int_{\rho}^{1/2}\left\|\frac{d\wstar}{dt}\right\|_2\,dt
    \leq \int_{\rho}^{1/2}\frac{\|\bm{c}\|_2}{\lambda}\,dt
    =\frac{\|\bm{c}\|_2}{\lambda}
        \left(\frac12-\rho\right).
\]
The same argument on any subinterval of $[0,\tfrac12]$ shows that
$\wstar(\rho)$ is Lipschitz. Taking the endpoint $\rho=\tfrac12$ and
using $\wstar(1/2)=\mathbf{0}$ gives
\[
    \|\wstar(\rho)\|_2
    \leq \frac{\|\bm{c}\|_2}{\lambda}
        \left(\frac12-\rho\right)
    \longrightarrow 0
    \qquad\text{as }\rho\to\frac12.
\]

\textit{(ii)} Recall $\hat\Sigma=\X^\top\X/n$. Writing
$s_i(\rho)=\expit(\mathbf{x}_i^\top\wstar(\rho))$, we have
$\mathbf{x}_i^\top\wstar(\rho)\to0$, hence $s_i(\rho)\to1/2$ and
$s_i(\rho)(1-s_i(\rho))\to1/4$. Therefore, the logistic Hessian is
\[
    \Hmat(\rho)
    =\frac1n\X^\top\operatorname{diag}\!\bigl(s_i(\rho)(1-s_i(\rho))\bigr)_{i=1}^n\X
    +\lambda\I
\]
Since each diagonal weight converges to $1/4$, it follows that
\[
    \Hmat(\rho)
    \to\frac1{4n}\X^\top\X+\lambda\I
    =\frac14\hat\Sigma+\lambda\I.
\]

Since $\alpha(1-\alpha)\leq1/4$ for every $\alpha\in[0,1]$, the pointwise bound $\Hmat(\rho) \preceq \tfrac{1}{4}\hat\Sigma + \lambda\I$ holds for every
$\rho$.

\textit{(iii)} We find the limit of the optimal loss. Recall
$v(\rho)=\Lcal_\rho(\wstar(\rho))$. Since both $\Lcal_\rho$ and
$\wstar(\rho)$ depend on $\rho$, the chain rule gives
\[
v'(\rho)=\nabla_{\w}\Lcal_\rho(\wstar(\rho))^\top
\frac{d\wstar}{d\rho}
+\frac{\partial\Lcal_\rho}{\partial\rho}\bigg|_{\wstar(\rho)}.
\]
The first term is zero by the stationarity condition. Using
$\Lcal_\rho(\w)=\Lcal_0(\w)+\rho\,\bm{c}^\top\w$,
we obtain
\[
v'(\rho)=\bm{c}^\top\wstar(\rho).
\]
Differentiating this and using
$\frac{d\wstar}{d\rho}=-\Hmat(\rho)^{-1}\bm{c}$ gives
\[
    v''(\rho)=\bm{c}^\top\frac{d\wstar}{d\rho}
    =-\bm{c}^\top\Hmat(\rho)^{-1}\bm{c}\leq0.
\]
Thus $v$ is concave and $v'$ is nonincreasing. Since
$v'(1/2)=\bm{c}^\top\wstar(1/2)=0$, we have $v'(\rho)\geq0$ for
$\rho<1/2$. Also,
\[
    v(1/2)=\Lcal_{1/2}(\mathbf{0})=\log2,
\]
because each sample has loss $\log2$ at zero logit and the ridge penalty
vanishes at $\mathbf{0}$. By continuity, $v(\rho)\to\log2$ as
$\rho\to\frac12$.
Hence the Rashomon loss tolerance $\epsilon v(\rho)$ rises to $\epsilon\log2>0$.
\end{proof}

\begin{NoHyper}
\begingroup
\def\thetheorem{\ref{cor:classification-volume}}
\begin{corollary}[Limiting ellipsoid volume]
\CorollaryClassificationVolume
\end{corollary}
\addtocounter{theorem}{-1}
\endgroup
\end{NoHyper}

\begin{proof}
The Hessian ellipsoid is
\[
    (\w-\wstar(\rho))^\top\Hmat(\rho)
    (\w-\wstar(\rho))\leq
    2\epsilon\Lcal_\rho(\wstar(\rho)).
\]
Set $\boldsymbol{\zeta}=\Hmat(\rho)^{1/2}
(\w-\wstar(\rho))$. Then
\[
    \|\boldsymbol{\zeta}\|_2^2
    =(\w-\wstar(\rho))^\top\Hmat(\rho)
      (\w-\wstar(\rho))
    \leq 2\epsilon\Lcal_\rho(\wstar(\rho)),
\]
so $\boldsymbol{\zeta}$ lies in a Euclidean ball of radius
$r=\sqrt{2\epsilon\Lcal_\rho(\wstar(\rho))}$. An $m$-dimensional ball
of radius $r$ has volume $V_m r^m$, which here equals
$V_m(2\epsilon\Lcal_\rho(\wstar(\rho)))^{m/2}$. The inverse
transformation is
$\w=\wstar(\rho)+\Hmat(\rho)^{-1/2}\boldsymbol{\zeta}$, with
Jacobian matrix
\[
    \frac{\partial\w}{\partial\boldsymbol{\zeta}}
    =\Hmat(\rho)^{-1/2},
    \qquad
    \left|\det\frac{\partial\w}{\partial\boldsymbol{\zeta}}\right|
    =\det(\Hmat(\rho))^{-1/2}.
\]
Thus, the volume formula is
\[
    \operatorname{Vol}(\Rhat_\epsilon(\rho))
    =V_m\bigl(2\epsilon\Lcal_\rho(\wstar(\rho))\bigr)^{m/2}
    \det(\Hmat(\rho))^{-1/2}.
\]

By part (iii), $v(\rho)\to\log2$. By part (ii),
$\Hmat(\rho)\to\Hmat_\infty$ as
$\rho\to\frac12$.
Since $\Hmat_\infty\succ0$ and the determinant is
continuous,
\[
    \det(\Hmat(\rho))^{-1/2}\longrightarrow
    \det(\Hmat_\infty)^{-1/2}.
\]
Finally, substituting these two limits into the volume formula gives
\[
    \operatorname{Vol}(\Rhat_\epsilon(\rho))
    \longrightarrow
    V_m(2\epsilon\log2)^{m/2}
    \det\!\left(\frac14\hat\Sigma+\lambda\I\right)^{-1/2}.
\]
\end{proof}

\begin{NoHyper}
\begingroup
\def\thetheorem{\ref{cor:classification-enforceable}}
\begin{corollary}[Eventual enforceability]
\CorollaryClassificationEnforceable
\end{corollary}
\addtocounter{theorem}{-1}
\endgroup
\end{NoHyper}

\begin{proof}
By definition, for $\mathbf{A}$ with full row rank,
\[
    \Delta_{\mathbf{A}}(\rho) = \tfrac12(\mathbf{A}\w^*(\rho))^\top \left( \mathbf{A} \Hmat(\rho)^{-1} \mathbf{A}^\top \right)^{-1} (\mathbf{A}\w^*(\rho)).
\]
By Thm.~\ref{thm:constraint_feasibility}, $\Delta_\mathbf{A}(\rho)$ is
the minimum quadratic loss increase over models satisfying
$\mathbf{A}\w=\mathbf{0}$. Since $\w=\mathbf{0}$
satisfies this constraint, the minimum is at most the cost of this
candidate. Its displacement from $\wstar(\rho)$ is $-\wstar(\rho)$, so
\[
    \Delta_\mathbf{A}(\rho)
    \leq\tfrac12(-\wstar(\rho))^\top\Hmat(\rho)(-\wstar(\rho))
    =\tfrac12\wstar(\rho)^\top\Hmat(\rho)\wstar(\rho).
\]
The cost is nonnegative because $\Hmat(\rho)\succ0$, hence
\[
    0\leq\Delta_\mathbf{A}(\rho).
\]
First, the Hessian bound in part (ii)
gives $\Hmat(\rho)\preceq\Hmat_\infty$. By the definition of this
matrix ordering, this implies
\[
    \tfrac12\wstar(\rho)^\top\Hmat(\rho)\wstar(\rho)
    \leq\tfrac12\wstar(\rho)^\top\Hmat_\infty\wstar(\rho).
\]
For any symmetric matrix $\mathbf{M}$ and vector $\mathbf{x}$,
\[
    \mathbf{x}^\top\mathbf{M}\mathbf{x}
    \leq\lambda_{\max}(\mathbf{M})\|\mathbf{x}\|_2^2.
\]
Applying this with $\mathbf{M}=\Hmat_\infty$ and
$\mathbf{x}=\wstar(\rho)$ gives
\[
    \tfrac12\wstar(\rho)^\top\Hmat_\infty\wstar(\rho)
    \leq\tfrac12\lambda_{\max}(\Hmat_\infty)
       \|\wstar(\rho)\|_2^2.
\]
Finally, the optimizer bound in part (i) gives
\[
    \|\wstar(\rho)\|_2
    \leq\frac{\|\bm{c}\|_2}{\lambda}
       \left(\tfrac12-\rho\right).
\]
Combining these inequalities and squaring the optimizer bound gives
\[
    \Delta_\mathbf{A}(\rho)
    \leq \frac{\lambda_{\max}(\Hmat_\infty)\|\bm{c}\|_2^2}{2\lambda^2}
       \left(\tfrac12-\rho\right)^2.
\]
Define
\[
C_{\mathrm{cost}}:=\frac{\lambda_{\max}(\Hmat_\infty)\|\bm{c}\|_2^2}{2\lambda^2}.
\]
Then, uniformly over every $\mathbf{A}$ with full row rank,
\[
0\leq\Delta_\mathbf{A}(\rho)\leq C_{\mathrm{cost}}\left(\tfrac12-\rho\right)^2,
\qquad \rho\in[0,1/2].
\]
In particular, $\Delta_\mathbf{A}(\rho)=O((\tfrac12-\rho)^2)$ as $\rho\to1/2$.
The bound holds throughout $[0,1/2]$, and the same constant works for every
$\mathbf A$ because the zero model satisfies every homogeneous constraint
$\mathbf A\bm\omega=\mathbf0$.

Since $\epsilon v(\rho)\to\epsilon\log2>0$ while $\Delta_\mathbf{A}(\rho)\to0$, there exists $\rho_0<1/2$ such that
\[
\Delta_\mathbf{A}(\rho)\leq\epsilon v(\rho)
\qquad\text{for all }\rho\in[\rho_0,1/2].
\]
By Thm.~\ref{thm:constraint_feasibility}, the constraint $\mathbf{A}\w=\mathbf{0}$ is therefore enforceable in $\Rhat_\epsilon(\rho)$ for every $\rho\in[\rho_0,1/2]$.
\end{proof}

\section{Proof of Cor.~\ref{cor:feature_drop_cost}}\label{app:cigar}

We first restate and prove Cor.~\ref{cor:feature_drop_cost} for ridge regression, then derive the corresponding costs for logistic regression and fixed-basis GAMs.

Recall that for linear models, $j$ denotes feature $j$ and $-j$ denotes all remaining features; a subscript $S,S$ on a matrix denotes its rows and columns corresponding to the index set $S$. For fixed-basis GAMs, $j$ denotes the coefficient block $\w_j$ and $-j$ the remaining coefficients, with $\Hmat_{j,j}$, $\Hmat_{j,-j}$, and $\Hmat_{-j,-j}$ denoting the corresponding blocks of the Hessian.

\begin{NoHyper}
\begingroup
\def\thetheorem{\ref{cor:feature_drop_cost}}
\begin{corollary}[Feature drop cost]
\CorollaryFeatureCost
\end{corollary}
\addtocounter{theorem}{-1}
\endgroup
\end{NoHyper}

\begin{proof}
For ridge regression, $\Hmat = \hat\Sigma + \lambda\I$. Thms.~\ref{thm:directional_bound} and~\ref{thm:constraint_feasibility} give the single feature reducibility cost $\Delta_j = \tfrac12(\omega^*_j)^2 / [\Hmat^{-1}]_{jj}$. The block-inverse calculation in App.~\ref{app:proof_general_constraints},
applied to the single coefficient $j$, gives
\[
    \bigl[\Hmat^{-1}\bigr]_{jj}^{-1} = \Hmat_{jj} - \Hmat_{j,-j}\Hmat_{-j,-j}^{-1}\Hmat_{-j,j}.
\]
Because features are standardized ($\hat\Sigma_{jj}=1$), we have $\Hmat_{jj} = 1 + \lambda$. The off-diagonal blocks satisfy $\Hmat_{j,-j} = \hat\Sigma_{j,-j}$ and $\Hmat_{-j,-j} = \hat\Sigma_{-j,-j} + \lambda\I_{m-1}$. Substituting:
\[
    \bigl[\Hmat^{-1}\bigr]_{jj}^{-1} = 1 + \lambda - \hat\Sigma_{j,-j}(\hat\Sigma_{-j,-j} + \lambda\I)^{-1}\hat\Sigma_{-j,j} = 1 + \lambda - R_j^2(\lambda),
\]
the last equality by the definition of $R_j^2(\lambda)$ in Cor.~\ref{cor:feature_drop_cost}.
Substituting this Schur complement into the cost gives
$\Delta_j = \tfrac12(\omega^*_j)^2(1 + \lambda - R_j^2(\lambda))$,
as claimed.

\end{proof}

\paragraph{Logistic regression.}
Recall $\Hmat = (1/n)\X^\top\mathbf{W}\X + \lambda\I$ from the Notation section, where
$\mathbf{W} = \mathrm{diag}(s_i(1-s_i))$ and
$s_i=\expit(\mathbf{x}_i^\top\wstar)$. By
Thm.~\ref{thm:constraint_feasibility}, the cost of dropping
feature $j$ is $\Delta_j=\tfrac12(\omega_j^*)^2/[\Hmat^{-1}]_{jj}$.
The Hessian diagonal is
\[
    \Hmat_{jj}=\frac1n\sum_i s_i(1-s_i)x_{ij}^2+\lambda.
\]
Thus, standardizing the features does not make $\Hmat_{jj}=1+\lambda$,
because the observations receive different curvature weights. Define
\[
    \tilde{R}_j^2(\lambda)
    := \frac{\Hmat_{j,-j}\Hmat_{-j,-j}^{-1}\Hmat_{-j,j}}{\Hmat_{jj}}.
\]
The scalar Schur complement gives
\[
    [\Hmat^{-1}]_{jj}^{-1}
    = \Hmat_{jj}-\Hmat_{j,-j}\Hmat_{-j,-j}^{-1}\Hmat_{-j,j}
    = \Hmat_{jj}\bigl(1-\tilde{R}_j^2(\lambda)\bigr).
\]
Therefore,
\[
    \Delta_j=\tfrac12(\omega_j^*)^2\Hmat_{jj}
    \bigl(1-\tilde{R}_j^2(\lambda)\bigr),
\]
where $\tilde{R}_j^2(\lambda)$ is the sample-weighted ridge-regularized
multiple correlation.

\paragraph{Fixed-basis GAMs.}
Let $\mathbf{C}_j$ and its eigendecomposition be
\[
    \mathbf{C}_j
    :=\Hmat_{j,j}^{-1/2}\Hmat_{j,-j}
      \Hmat_{-j,-j}^{-1}\Hmat_{-j,j}\Hmat_{j,j}^{-1/2}
    =\sum_{k=1}^{B_j}\gamma_k\mathbf{u}_k\mathbf{u}_k^\top,
\]
where $\mathbf{u}_1,\ldots,\mathbf{u}_{B_j}$ are orthonormal. Then the cost of dropping feature $j$ is
\[
    \Delta_j
    =\tfrac12\sum_{k=1}^{B_j}(1-\gamma_k)
    \left(\mathbf{u}_k^\top\Hmat_{j,j}^{1/2}\w_j^*\right)^2.
\]
To derive this expression, dropping feature $j$ means dropping its coefficient block
$\w_j$. The block selector $\mathbf{V}_j$ satisfies
$\mathbf{V}_j^\top\w=\w_j$, so the constraint matrix is
$\mathbf{A}=\mathbf{V}_j^\top$. Thm.~\ref{thm:constraint_feasibility}
then gives
\[
    \Delta_j=\tfrac12(\w_j^*)^\top
    [[\Hmat^{-1}]_{j,j}]^{-1}\w_j^*.
\]
Since $\lambda>0$, $\Hmat\succ0$ and its principal block
$\Hmat_{j,j}\succ0$, so $\Hmat_{j,j}^{1/2}$ and its inverse exist. The
block Schur complement gives
\[
    [[\Hmat^{-1}]_{j,j}]^{-1}
    =\Hmat_{j,j}-\Hmat_{j,-j}\Hmat_{-j,-j}^{-1}\Hmat_{-j,j}
    =\Hmat_{j,j}^{1/2}(\I-\mathbf{C}_j)\Hmat_{j,j}^{1/2}.
\]
The matrix $\mathbf{C}_j$ is positive semidefinite because it factors as
\[
    \left(\Hmat_{j,j}^{-1/2}\Hmat_{j,-j}\Hmat_{-j,-j}^{-1/2}\right)
    \left(\Hmat_{j,j}^{-1/2}\Hmat_{j,-j}\Hmat_{-j,-j}^{-1/2}\right)^\top.
\]
Thus its eigenvalues $\gamma_k$ are the squared singular values of the first factor. For squared-loss GAMs, these are the ridge-regularized squared canonical correlations between feature block $j$ and the remaining basis functions. Substituting the eigendecomposition of $\mathbf{C}_j$ into the block cost gives the stated formula. Since $\mathbf{C}_j\succeq0$ and the Schur complement is positive definite, $\I-\mathbf{C}_j\succ0$, so $0\leq\gamma_k<1$. Thus, stronger correlation along a fixed direction of the fitted component lowers its reducibility cost, holding the fitted coefficients and within-block curvature fixed.

\section{Proof of Prop.~\ref{prop:sparsification_consensus}}\label{app:noise-consensus}

We restate and prove Prop.~\ref{prop:sparsification_consensus} below. The argument uses only the inclusion $\mathcal{S}_K\subseteq\Rhat_\epsilon$ and Def.~\ref{def:rashomon-consensus}, so it holds at every noise level and for both loss functions.

\begin{NoHyper}
\begingroup
\def\thetheorem{\ref{prop:sparsification_consensus}}
\begin{proposition}[Consensus under sparsification]
\PropositionConsensus
\end{proposition}
\addtocounter{theorem}{-1}
\endgroup
\end{NoHyper}

\begin{proof}
Let $\mathcal{S}_K\subseteq\Rhat_\epsilon$ be the sparsified slice at any fixed noise level, and suppose sample $i$ is contested in $\mathcal{S}_K$.
By Def.~\ref{def:rashomon-consensus} the models in $\mathcal{S}_K$ do not all
assign sample $i$ the same label, so there are
$\bm{\omega}^{(1)},\bm{\omega}^{(2)}\in\mathcal{S}_K$ with
\[
    \mathbf{z}_i^\top\bm{\omega}^{(1)}\leq 0
    <\mathbf{z}_i^\top\bm{\omega}^{(2)},
\]
since a model assigns sample $i$ the label
$\mathbf{1}_{\mathbf{z}_i^\top\bm{\omega}>0}$. Both models lie in
$\Rhat_\epsilon$, which is therefore not in consensus on sample $i$ either, so
sample $i$ is contested in $\Rhat_\epsilon$. Hence
\[
    \mathrm{Cont}(\mathcal{S}_K)
    \subseteq\mathrm{Cont}(\Rhat_\epsilon),
    \qquad\text{and in particular}\qquad
    |\mathrm{Cont}(\mathcal{S}_K)|\leq|\mathrm{Cont}(\Rhat_\epsilon)|.
\]
\end{proof}

\section{Experimental Setup}\label{app:experiment-setup}

\paragraph{Datasets.}
Tab.~\ref{tab:datasets} summarizes all datasets. For classification (Fig.~\ref{fig:pathway-contrast}a), we use seven tabular benchmarks from OpenML \datasetcite{vanschoren2013openml}, FICO/HELOC accessed through OpenML \datasetcite{fico2018heloc,vanschoren2013openml}, and ProPublica COMPAS \datasetcite{larson2016compas_analysis}. For the regression GAMs, we use Automobile (predicting car price) \datasetcite{schlimmer1985automobile} and Diabetes \datasetcite{pedregosa2011scikit_learn}. We divide each feature into quantile bins and use their indicators as the GAM basis functions, following~\citet{lou2013ga2m}. We fit these GAMs using ridge regression under additive Gaussian noise $\sigma \in [0, 0.50]$, with targets standardized to unit variance.

\begin{table}[h]
\centering
\small
\caption{Licensing and data source information for all datasets used. Counts are reported after preprocessing; $d$ denotes the number of features (basis functions for GAMs), excluding the intercept. We use the abbreviations cls: classification; reg: regression.}
\label{tab:datasets}
\begin{tabular}{@{}llrrlll@{}}
\toprule
Dataset & Task & $n$ & $d$ & License & Citation \\
\midrule
Spambase & cls & 4,601 & 57 & CC BY 4.0 & \citep{hopkins1999spambase} \\
Ionosphere & cls & 351 & 34 & CC BY 4.0 & \citep{sigillito1989ionosphere} \\
Heart-Statlog & cls & 270 & 13 & CC BY 4.0 & \citep{michie1994statlog} \\
MAGIC & cls & 19,020 & 10 & CC BY 4.0 & \citep{bock2004magic} \\
German Credit & cls & 1,000 & 48 & CC BY 4.0 & \citep{hofmann1994german} \\
Pima Diabetes & cls & 768 & 8 & Publicly Available & \citep{smith1988pima} \\
FICO/HELOC & cls & 10,000 & 22 & FICO & \citep{fico2018heloc} \\
COMPAS & cls & 6,172 & 12 & Publicly Available & \citep{larson2016compas_analysis} \\
Red Wine Quality & cls & 1,599 & 11 & CC BY 4.0 & \citep{cortez2009wine} \\
\midrule
Automobile & reg & 159 & 137 & CC BY 4.0 & \citep{schlimmer1985automobile} \\
Diabetes & reg & 442 & 71 & BSD & \citep{efron2004lars} \\
\bottomrule
\end{tabular}
\end{table}

\paragraph{Preprocessing.}
Selective scaling~\citep{turbal2025ellice}, i.e., \texttt{StandardScaler} fitted on the training fold only, applied to columns with $>2$ unique values. Quantile binarized datasets use 0/1 indicators without standardization.

\paragraph{Model fitting.}
We use $\ell_2$-regularized logistic regression with $\lambda = 10^{-2}$ and relative loss tolerance $\epsilon=0.01$, fitted by L-BFGS. We report results for other values of $\epsilon$ in Fig.~\ref{fig:eps-sensitivity}, which show the same trends. We use the expected loss under uniform label noise at each noise level $\rho$, so $\w^*(\rho)$ is deterministic in $\rho$ (no stochastic label sampling). Our error bands reflect variance across CV folds.

\paragraph{Noise values.}
We used $\rho \in [0, 0.30]$, with 25 equally spaced points. This matches realistic label noise levels: \citet{boner2024noise_without_learning} use $\rho \in [0, 0.30]$ and \citet{semenova2023noise_path} use $\rho \in [0, 0.25]$, citing real world label noise of $8$--$38.5\%$.

\paragraph{Evaluation.}
Unless noted otherwise, we use 5-fold stratified CV. Enforceability ($\Delta_\mathbf{A} \leq \epsilon\,\Lcal(\wstar)$) is computed on the training fold, and the contested fraction on the held-out test fold. Error bands are $\pm 1$ std across folds. Initial noise is estimated as ($1 - \text{test accuracy}$) averaged across the 5 folds, following~\citet{boner2024noise_without_learning}.

\paragraph{Synthetic enclosure experiment.}
The synthetic bound comparison in App.~\ref{app:experiments:bootstrap} uses ridge logistic regression with $n=500$, $p=10$, $\lambda=0.01$, and no intercept across 20 trials. Features are correlated linear combinations of independent uniform inputs, and coefficient vectors have norm $3$. For each dataset and tolerance, we estimate precision from 50,000 points sampled uniformly from the Hessian ellipsoid and compare boundaries along 512 directions with unit Hessian length. The data generator, correlation values, and loss tolerances are described there.

\paragraph{Software and compute.}
All experiments are run on an Apple M3 Pro with 18GB RAM and 11 cores, and were completed in under 2 hours. Software: Python 3.13, NumPy, SciPy, scikit-learn, Matplotlib.

\section{Additional Experiments}
\label{app:experiments}

\subsection{Volume trajectories under label noise}
\label{app:volume-trajectories}

\begin{figure}[!ht]
\centering
\includegraphics[width=\linewidth]{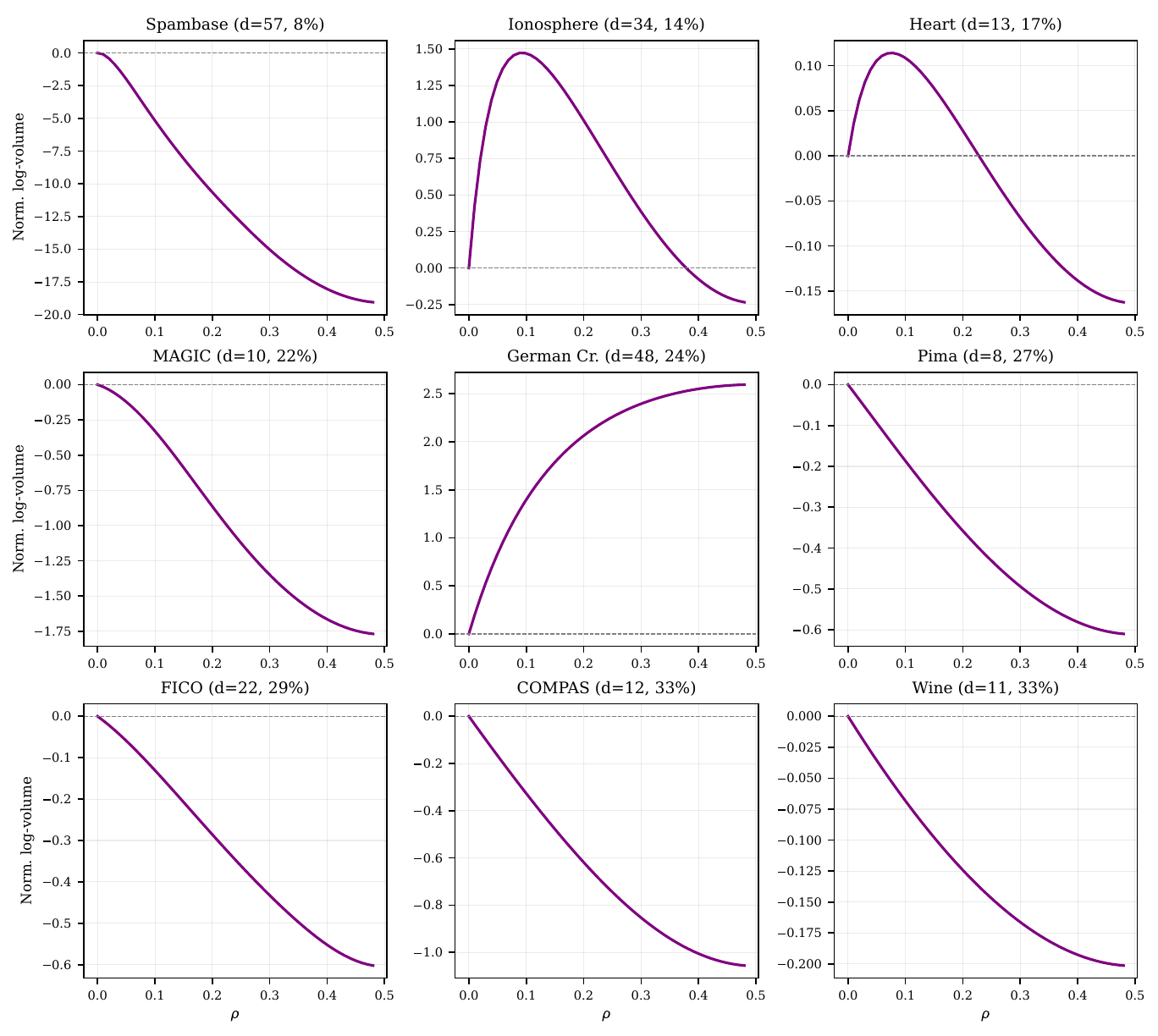}
\caption{Normalized log-volume of the Hessian ellipsoid vs.\ uniform label noise with flip rate $\rho$ for 9 classification datasets. Each panel shows $\log\mathrm{Vol}(\Rhat_\epsilon(\rho)) - \log\mathrm{Vol}(\Rhat_\epsilon(0))$. Percentages indicate the initial noise proxy ($1 - \text{test accuracy}$). Here we are optimizing the expected noisy loss ($\Lcal_\rho$ defined in \S\ref{sec:setup}), hence the smoothness of curves. Volume decreases monotonically on 6/9 datasets.}
\label{fig:volume-continuous}
\end{figure}

Fig.~\ref{fig:volume-continuous} shows how the Hessian ellipsoid's volume changes with uniform label noise across nine classification datasets. We fit the expected noisy loss on each full dataset at 50 equally spaced noise levels over $\rho\in[0,0.48]$. We find that volume decreases monotonically on six datasets. Ionosphere and Heart show an initial increase followed by a decrease, while German Credit increases throughout the tested range. Together with \S\ref{sec:experiments:feasibility}, these results show that more constraints can become enforceable even as the ellipsoid shrinks.

\clearpage
\subsection{Sensitivity to Rashomon tolerance}
\label{app:eps-sensitivity}

\begin{figure}[!ht]
\centering
\includegraphics[width=\linewidth]{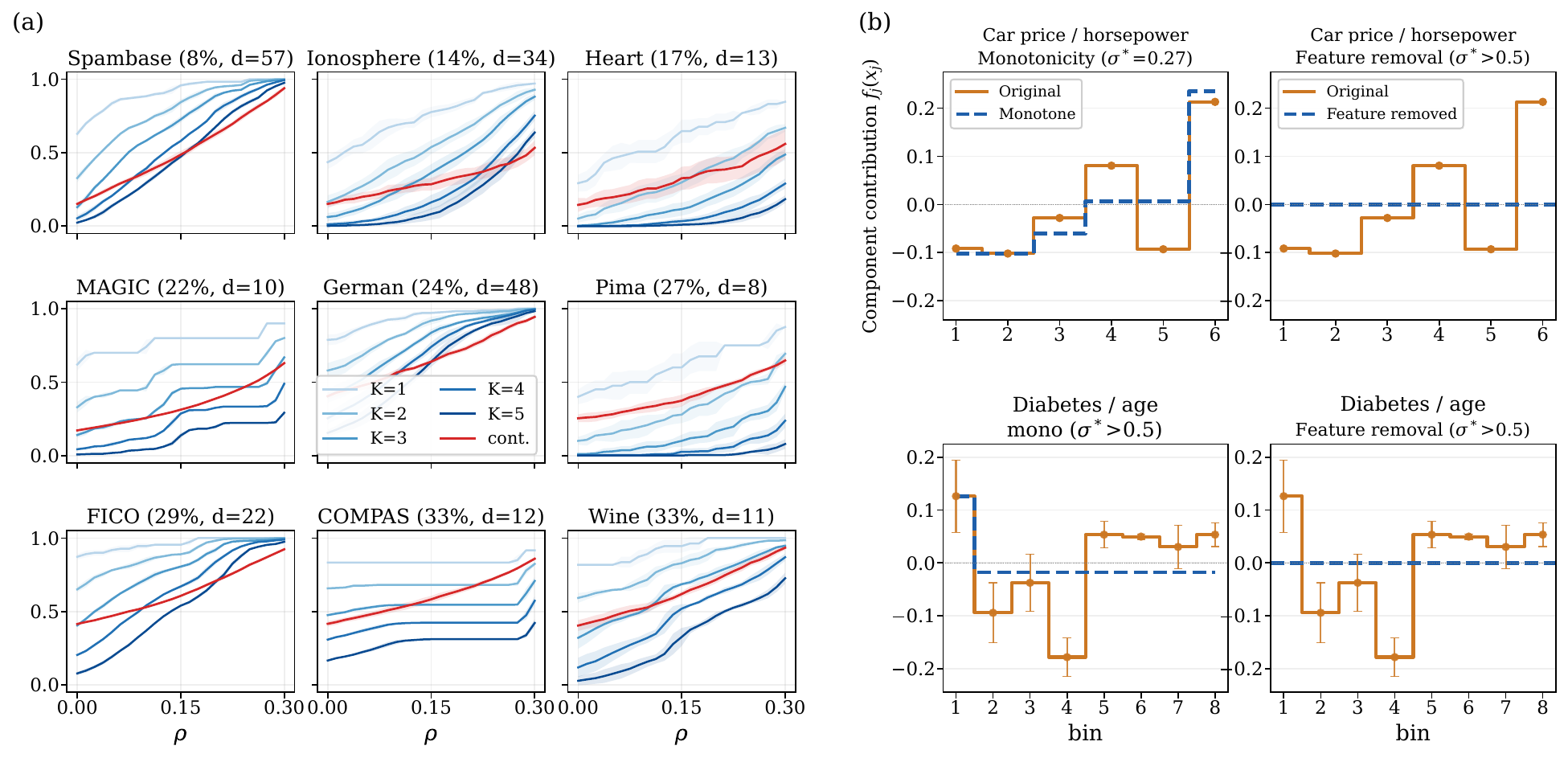}\\[4pt]
\includegraphics[width=\linewidth]{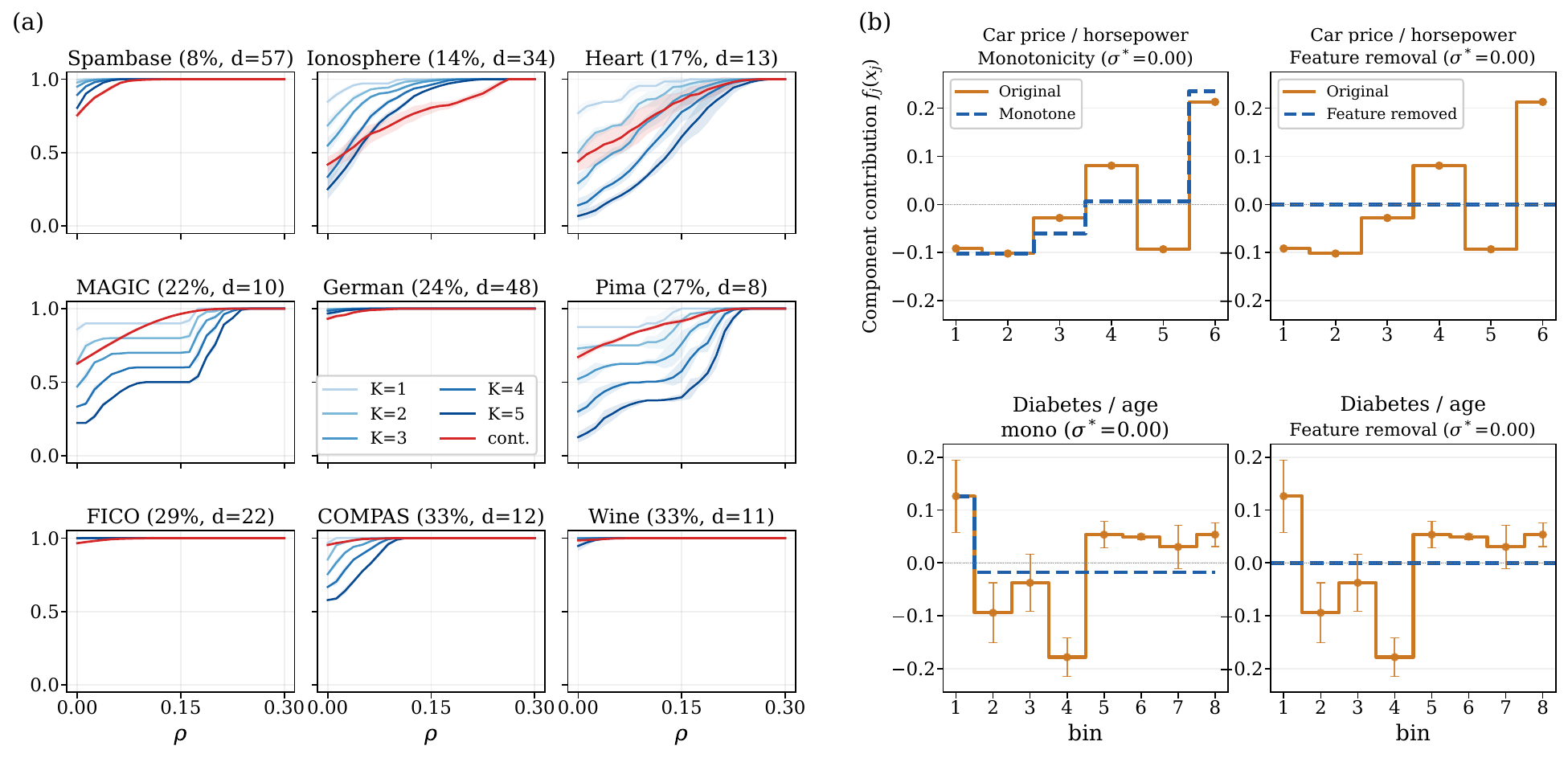}
\caption{Sensitivity of Fig.~\ref{fig:pathway-contrast} to Rashomon tolerance. \emph{Top:} $\epsilon = 0.005$. \emph{Bottom:} $\epsilon = 0.05$. The main text uses $\epsilon = 0.01$.}
\label{fig:eps-sensitivity}
\end{figure}

The main experiments use $\epsilon = 0.01$. In Fig.~\ref{fig:pathway-contrast}(b), removing the age component in Diabetes is not enforceable throughout the tested noise range $\sigma\in[0,0.5]$. Fig.~\ref{fig:eps-sensitivity} repeats the experiments in Fig.~\ref{fig:pathway-contrast} at $\epsilon \in \{0.005, 0.05\}$. At $\epsilon = 0.005$ the Rashomon set is tighter, as enforceability curves rise more slowly in panel~(a) and the regression thresholds $\sigma^*$ increase. For Car price (horsepower), monotonicity is enforceable at $\sigma^* = 0.273$, while feature removal requires $\sigma^* = 0.623$, outside the plotted range. At $\epsilon = 0.05$, both constraints are already enforceable at zero noise for both GAMs.

\clearpage
\subsection{Comparison with black-box models}
\label{app:blackbox-comparison}

We compare the test accuracies of (1) a sparse logistic model, (2) the full logistic model, and (3) XGBoost (a black-box model) on all nine classification datasets under label noise. Tabs.~\ref{tab:blackbox-comparison-rho01} and~\ref{tab:blackbox-comparison} show the results for $\rho=0$ and $\rho=0.15$, respectively.

``Sparse logistic'' is produced by greedy feature elimination using our framework's joint reducibility cost $\Delta_\mathbf{A}$ within the Rashomon loss tolerance, with $\epsilon=0.01$, evaluated using the Hessian ellipsoid, followed by refitting on the retained features. Note that our main results, including Prop.~\ref{prop:sparsification_consensus}, study constrained subsets of the original Rashomon set, keeping the loss threshold fixed relative to the optimum before dropping features. Here, we use that threshold for feature selection, then refit to produce a
sparse model (rather than characterize the subset $\mathcal{S}_K$) for test accuracy comparisons.

At $\rho=0.15$, we find this drops approximately 5 to 31 of the original features per dataset, averaged across folds. All models use the same flipped training labels and are evaluated on the original test labels. We find that at both noise levels, the sparse logistic models exceed tuned XGBoost in mean test accuracy on 3 of 9 datasets.

\begin{table}[htbp]
\centering
\caption{Test accuracy (mean $\pm$ std, 5-fold CV as in Fig.~\ref{fig:pathway-contrast}(a)) at label flip rate $\rho=0$ (note the original labels may already be noisy). ``Features kept'' is the sparse model's mean feature count across folds out of the original total, excluding the intercept. All models tuned with 3-fold CV (XGBoost: depth, learning rate, number of trees; logistic: ridge penalty $\lambda$).}
\label{tab:blackbox-comparison-rho01}
\begin{tabular}{lcccc}
\toprule
Dataset & Features kept & Sparse logistic & Full logistic & XGBoost \\
\midrule
COMPAS & $2.0/12$ & $0.679\pm0.009$ & $0.675\pm0.017$ & $0.684\pm0.015$ \\
Spambase & $41.4/57$ & $0.921\pm0.008$ & $0.923\pm0.007$ & $0.949\pm0.003$ \\
Ionosphere & $19.8/34$ & $0.860\pm0.028$ & $0.872\pm0.035$ & $0.929\pm0.035$ \\
Heart & $9.8/13$ & $0.833\pm0.045$ & $0.837\pm0.046$ & $0.807\pm0.060$ \\
MAGIC & $4.0/10$ & $0.787\pm0.007$ & $0.790\pm0.007$ & $0.885\pm0.005$ \\
Pima & $4.8/8$ & $0.766\pm0.016$ & $0.776\pm0.019$ & $0.759\pm0.028$ \\
FICO & $9.2/22$ & $0.707\pm0.009$ & $0.711\pm0.010$ & $0.717\pm0.011$ \\
German & $23.4/48$ & $0.766\pm0.006$ & $0.757\pm0.012$ & $0.759\pm0.010$ \\
Wine & $6.4/11$ & $0.878\pm0.015$ & $0.882\pm0.013$ & $0.896\pm0.011$ \\
\bottomrule
\end{tabular}
\end{table}

\begin{table}[htbp]
\centering
\caption{Test accuracy (mean $\pm$ std, 5-fold CV) at label flip rate $\rho=0.15$, using the same tuning setup as Tab.~\ref{tab:blackbox-comparison-rho01}.}
\label{tab:blackbox-comparison}
\begin{tabular}{lcccc}
\toprule
Dataset & Features kept & Sparse logistic & Full logistic & XGBoost \\
\midrule
COMPAS & $2.0/12$ & $0.678\pm0.007$ & $0.671\pm0.013$ & $0.680\pm0.013$ \\
Spambase & $25.8/57$ & $0.889\pm0.005$ & $0.899\pm0.004$ & $0.929\pm0.007$ \\
Ionosphere & $16.0/34$ & $0.843\pm0.060$ & $0.846\pm0.056$ & $0.886\pm0.032$ \\
Heart & $7.6/13$ & $0.819\pm0.075$ & $0.796\pm0.075$ & $0.767\pm0.088$ \\
MAGIC & $2.4/10$ & $0.785\pm0.007$ & $0.788\pm0.008$ & $0.870\pm0.004$ \\
Pima & $3.4/8$ & $0.762\pm0.031$ & $0.751\pm0.040$ & $0.721\pm0.046$ \\
FICO & $6.8/22$ & $0.700\pm0.007$ & $0.710\pm0.012$ & $0.715\pm0.010$ \\
German & $18.0/48$ & $0.741\pm0.009$ & $0.757\pm0.017$ & $0.708\pm0.038$ \\
Wine & $2.8/11$ & $0.868\pm0.012$ & $0.872\pm0.014$ & $0.876\pm0.010$ \\
\bottomrule
\end{tabular}
\end{table}

\clearpage

\section{Ellipsoidal Approximation of the Rashomon Set}\label{app:ellipsoidal-approximation}
\label{app:experiments:bootstrap}

Recall that many of our results are derived using the Hessian ellipsoidal approximation of the Rashomon set centered at the optimizer, $\Rhat_{\epsilon}$. For squared loss, this is the exact Rashomon set, but for logistic loss, $\Rhat_\epsilon$ is a second-order approximation. We provide a bound on the quality of this approximation. A Taylor bound on the loss shows that for some tolerance $\epsilon_{\rm in}$, the Hessian ellipsoid $\Rhat_{\epsilon_{\rm in}}$ is fully contained by the true Rashomon set; and, for $\epsilon_{\rm out}$ small enough, a larger Hessian ellipsoid $\Rhat_{\epsilon_{\rm out}}$ contains the entire true Rashomon set (Thm.~\ref{thm:third_derivative_bounds}). In the case of ridge logistic regression, these bounds can be computed directly from the data (Cor.~\ref{cor:logistic_third_derivative_bounds}). We also empirically measure the quality of the ellipsoidal approximation on synthetic data. 

\newcommand{\TheoremNestedSets}{%
Let the loss function $\Lcal : \mathbb{R}^m \to \mathbb{R}$ be three times continuously differentiable. Let $\w^*$ satisfy $\nabla \Lcal(\w^*) = \mathbf{0}$, assume $\Lcal(\w^*)>0$, and let the Hessian $\Hmat = \nabla^2 \Lcal(\w^*) \succ 0$ with minimum eigenvalue $\mu = \lambda_{\min}(\Hmat)$. Let $M_3$ be a uniform bound on the third-order \emph{directional} derivative,
\[
    M_3 \;\geq\; \sup_{\w\in\mathbb{R}^m}\; \sup_{\|\mathbf{u}\|_2=1} \bigl|\nabla^3\Lcal(\w)[\mathbf{u},\mathbf{u},\mathbf{u}]\bigr|,
\]
so that $|\nabla^3\Lcal(\w)[\mathbf{u},\mathbf{u},\mathbf{u}]| \leq M_3\|\mathbf{u}\|_2^3$ for every $\w,\mathbf{u}\in\mathbb{R}^m$. Assume also that the exact Rashomon set $\Rcal_\epsilon$ is connected.

Define the normalized Taylor error bound $\delta_1(\epsilon)$ and the error ratio $\eta$ by:
\[
    \delta_1(\epsilon) = \frac{M_3}{6} \sqrt{\Lcal(\w^*)} \left( \frac{2\epsilon}{\mu} \right)^{3/2}, \quad \text{and} \quad \eta = \frac{\delta_1(\epsilon)}{\epsilon}.
\]
For every $\epsilon>0$, let $\epsilon_{\rm in}\in(0,\epsilon]$ be the unique solution of
\[
    \epsilon_{\rm in}+\delta_1(\epsilon_{\rm in})=\epsilon.
\]
Then
\[
    \Rhat_{\epsilon_{\rm in}}\subseteq\Rcal_\epsilon.
\]
The outer inclusion additionally requires $\eta<2/(3\sqrt3)$.
If $\eta=0$, set $\delta_2(\epsilon)=0$. If $0<\eta<\frac{2}{3\sqrt{3}}$, let $u^*\in(0,2/3)$ be the smaller positive solution of $u^2(1-u)=\eta^2$, and define the outer approximation error bound $\delta_2(\epsilon)$ as:
\[
    \delta_2(\epsilon) = \frac{\epsilon u^*}{1 - u^*}.
\]
Under this condition, define $\epsilon_{\rm out}:=\epsilon+\delta_2(\epsilon)$. Then
\[
    \Rhat_{\epsilon_{\rm in}}\subseteq\Rcal_\epsilon\subseteq\Rhat_{\epsilon_{\rm out}}.
\]
}

\begin{theorem}[Taylor bounds]\label{thm:third_derivative_bounds}
\TheoremNestedSets
\end{theorem}

\begin{proof}
For a three times continuously differentiable loss, Taylor's theorem at the ERM gives
\begin{align}
    \Lcal(\w)
    &=\hat{\Lcal}(\w)+R_3(\w),
\end{align}
where, since $\nabla\Lcal(\w^*)=\mathbf{0}$,
\[
    \hat{\Lcal}(\w) = \Lcal(\w^*) + \frac{1}{2} (\w - \w^*)^\top \Hmat (\w - \w^*),
    \qquad \Hmat=\nabla^2\Lcal(\w^*).
\]
The third-derivative bound gives the following bound on the quadratic approximation error:
$|R_3(\w)|\leq(M_3/6)\|\w-\w^*\|_2^3$.

Let $r=\|\w-\w^*\|_2$ and set
\[
    r_0=\sqrt{\frac{2\epsilon\Lcal(\w^*)}{\mu}},
    \qquad
    \frac{M_3}{6}r_0^3=\delta_1(\epsilon)\Lcal(\w^*).
\]

\textit{Inner inclusion.} The function $s\mapsto s+\delta_1(s)$ is continuous,
strictly increasing on $[0,\infty)$, zero at $s=0$, and unbounded.
Thus $\epsilon_{\rm in}$ exists uniquely and belongs to $(0,\epsilon]$.
Since $\mu$ is the smallest eigenvalue of $\Hmat$, $(\w-\w^*)^\top\Hmat(\w-\w^*) \geq \mu\|\w-\w^*\|_2^2=\mu r^2$
For $\w\in\Rhat_{\epsilon_{\rm in}}$,
the ellipsoid definition also bounds this quadratic form from above:
\[
    \mu r^2
    \leq (\w-\w^*)^\top\Hmat(\w-\w^*)
    \leq 2\epsilon_{\rm in}\Lcal(\w^*).
\]
Dividing by $\mu>0$ gives
\[
    r^2\leq\frac{2\epsilon_{\rm in}\Lcal(\w^*)}{\mu}.
\]
Consequently,
\[
\begin{aligned}
    \Lcal(\w)-\Lcal(\w^*)
    &\leq\hat{\Lcal}(\w)-\Lcal(\w^*)+|R_3(\w)|\\
    &\leq\bigl[\epsilon_{\rm in}+\delta_1(\epsilon_{\rm in})\bigr]\Lcal(\w^*)\\
    &=\epsilon\Lcal(\w^*),
\end{aligned}
\]
as desired.
Since $\delta_1$ is nondecreasing and $\epsilon_{\rm in}\leq\epsilon$, then
$\epsilon_{\rm in}\geq\max\{0,\epsilon-\delta_1(\epsilon)\}$.

\textit{Outer inclusion.} If $\eta=0$, then $M_3=0$ and the loss is exactly quadratic, so the exact Rashomon set equals its Hessian ellipsoid. 
Now suppose
$0<\eta<2/(3\sqrt{3})$ and let $\w\in\Rcal_\epsilon$.
The quadratic Taylor term satisfies $\frac{1}{2} (\w - \w^*)^\top \Hmat (\w - \w^*) \geq \mu r^2/2$, and the third-order error satisfies
$R_3(\w)\geq-M_3r^3/6$. Together these give the lower bound
below; the upper bound follows from $\w\in\Rcal_\epsilon$:
\[
    \frac{\mu}{2}r^2-\frac{M_3}{6}r^3
    \leq\Lcal(\w)-\Lcal(\w^*)
    \leq\epsilon\Lcal(\w^*).
\]

From this, we may set $t := r/r_0$ obtain
\begin{align*}
    \frac{\mu}{2}r^2-\frac{M_3}{6}r^3 &\leq \epsilon\Lcal(\w^*) \\
    \iff \left(\frac{\mu}{2}r^2-\frac{M_3}{6}r^3\right)/(\epsilon \Lcal(\w^*)) &\leq 1 \\
    \iff \left(\frac{\mu}{2}r^2-\frac{M_3}{6}r^3\right) / (\mu r_0^2/2) &\leq 1  &\text{definition of } r_0 \\
    \iff t^2 - \frac{M_3}{3 \mu} r_0 t^3 &\leq 1 & \text{definition of } t\\
    \iff t^2 - \eta t^3 & \leq 1 &\text{plug in } r_0 &\text{ and rearrange}
\end{align*}

Rearranging, we obtain
\[
    P(t):=\eta t^3-t^2+1\geq0.
\]
The derivative $P'(t)=t(3\eta t-2)$ is negative for $t \in (0,2/(3\eta))$
and positive thereafter. Moreover,
\[
    P(0)=1,\qquad
    P\left(\frac{2}{3\eta}\right)=1-\frac{4}{27\eta^2}<0,
    \qquad P(t)\to\infty\quad\text{as }t\to\infty.
\]
Thus $P$ has one negative root and two positive roots $t^*<2/(3\eta)<t^{**}$, and
$P(t)\geq0$ for $t\geq0$ exactly when
$t\in[0,t^*]\cup[t^{**},\infty)$.

Since $\Rcal_\epsilon$ is connected, the scaled distances
$t=\|\w-\w^*\|_2/r_0$ form an interval containing zero,
because $\w^*\in\Rcal_\epsilon$. This interval cannot
intersect $(t^*,t^{**})$, where $P(t)<0$, so $t\leq t^*$ for every
$\w\in\Rcal_\epsilon$.

Fig.~\ref{fig:taylor-polynomial-gap} illustrates how the interval where $P(t)<0$ separates the two regions where $P(t)\geq0$.
Connectedness therefore restricts the scaled distances to $[0,t^*]$.

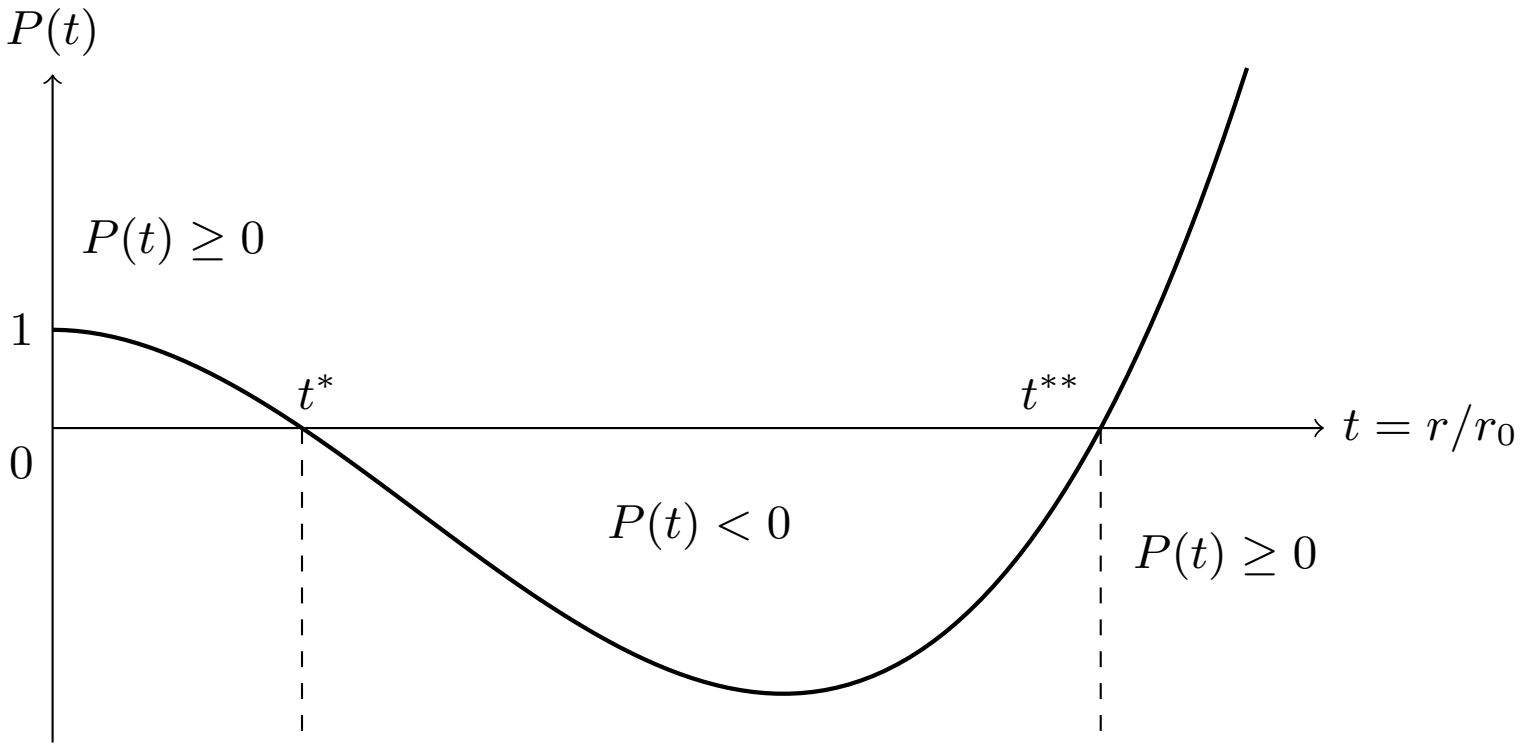
\begin{figure}[htbp]
\centering
\begin{tikzpicture}[x=1.45cm,y=0.65cm,font=\small]
  \draw[->] (0,-3.2) -- (0,3.6) node[above] {$P(t)$};
  \draw[->] (0,0) -- (5.8,0) node[right] {$t=r/r_0$};
  \draw[dashed] (1.1378,0) -- (1.1378,-3.1);
  \draw[dashed] (4.7813,0) -- (4.7813,-3.1);
  \draw[thick,domain=0:5.45,samples=100]
    plot (\x,{1-\x*\x+0.2*\x*\x*\x});
  \node[left] at (0,1) {$1$};
  \node[below left] at (0,0) {$0$};
  \node[above,xshift=3pt] at (1.1378,0) {$t^*$};
  \node[above left] at (4.7813,0) {$t^{**}$};
  \node at (0.55,1.9) {$P(t)\geq0$};
  \node at (2.95,-1) {$P(t)<0$};
  \node at (5.35,-1.3) {$P(t)\geq0$};
\end{tikzpicture}
\caption{The graph of $P(t)=1-t^2+0.2t^3$, with roots $t^*$ and $t^{**}$ marked.}
\label{fig:taylor-polynomial-gap}
\end{figure}

Set $u^*=\eta t^*$. Since $P(t^*)=0$ and $0<u^*<2/3$, this is the
smaller positive solution of $u^2(1-u)=\eta^2$. In particular,
\[
    \eta(t^*)^3
    =\frac{(u^*)^3}{\eta^2}
    =\frac{u^*}{1-u^*}
    =\frac{\delta_2(\epsilon)}{\epsilon}.
\]
Using $t\leq t^*$ and $|R_3(\w)|\leq M_3r^3/6$ gives
\[
\begin{aligned}
    \hat{\Lcal}(\w)-\Lcal(\w^*)
    &\leq\Lcal(\w)-\Lcal(\w^*)+\frac{M_3}{6}r^3\\
    &\leq\epsilon\Lcal(\w^*)(1+\eta t^3)\\
    &\leq(\epsilon+\delta_2(\epsilon))\Lcal(\w^*).
\end{aligned}
\]
Hence $\w\in\Rhat_{\epsilon_{\rm out}}$.
\end{proof}

The error bound $\delta_1(\epsilon)$ increases with $M_3$ and decreases with the smallest Hessian eigenvalue $\mu$, while keeping the other quantities fixed. For ridge logistic regression, we can compute the derivative bound explicitly: $M_3=(\sqrt3/18)R_x\lambda_{\max}(\hat\Sigma)$. Substituting this bound into Thm.~\ref{thm:third_derivative_bounds} gives the following corollary.

\newcommand{\CorollaryLogisticBound}{%
Let $\lambda>0$, $R_x=\max_i\|\mathbf{x}_i\|_2$ be the maximum feature norm, and let $\hat\Sigma=\frac{1}{n}\X^\top\X$ be the empirical second-moment matrix. Define the computable upper bound
\[ \bar\delta_1(\epsilon) := \frac{\sqrt{3}}{108} R_x \lambda_{\max}(\hat\Sigma) \sqrt{\Lcal(\w^*)} \left( \frac{2\epsilon}{\lambda_{\min}(\Hmat)} \right)^{3/2}, \qquad \bar\eta=\frac{\bar\delta_1(\epsilon)}{\epsilon}. \]
For every $\epsilon>0$, let $\epsilon_{\rm in}\in(0,\epsilon]$ be the unique solution of
$\epsilon_{\rm in}+\bar\delta_1(\epsilon_{\rm in})=\epsilon$. Then
\[
    \Rhat_{\epsilon_{\rm in}}\subseteq\Rcal_\epsilon.
\]
If $\bar\eta<2/(3\sqrt3)$, an outer bound is also available.
If $\bar\eta=0$, set $\delta_2(\epsilon)=0$. If $0<\bar\eta<\frac{2}{3\sqrt{3}}$, let $u^*\in(0,2/3)$ be the smaller positive solution of $u^2(1-u)=\bar\eta^2$ and set $\delta_2(\epsilon)=\epsilon u^*/(1-u^*)$. Under this condition, define $\epsilon_{\rm out}:=\epsilon+\delta_2(\epsilon)$. Then
\[ \Rhat_{\epsilon_{\rm in}}\subseteq\Rcal_\epsilon\subseteq\Rhat_{\epsilon_{\rm out}}. \]
}

\begin{corollary}[Taylor bounds for logistic regression]\label{cor:logistic_third_derivative_bounds}
\CorollaryLogisticBound
\end{corollary}

\begin{proof}
The ridge penalty has zero third derivative. For the logistic loss,
\[
    \frac{\partial^3\phi(\xi,y)}{\partial \xi^3}=\alpha(1-\alpha)(1-2\alpha),
    \qquad \alpha=\expit(\xi).
\]
The absolute value is maximized at $\alpha=1/2\pm\sqrt{3}/6$, where it equals
$\sqrt{3}/18$. For any $\w$ and direction $\mathbf{v}$,
Cauchy--Schwarz gives
$|\mathbf{x}_i^\top\mathbf{v}|\leq R_x\|\mathbf{v}\|_2$, so
\[
\begin{aligned}
    |\nabla^3\Lcal(\w)[\mathbf{v},\mathbf{v},\mathbf{v}]|
    &\leq\frac{\sqrt{3}}{18n}\sum_{i=1}^n|\mathbf{x}_i^\top\mathbf{v}|^3\\
    &\leq\frac{\sqrt{3}}{18}R_x\|\mathbf{v}\|_2
        \left(\frac{1}{n}\sum_{i=1}^n(\mathbf{x}_i^\top\mathbf{v})^2\right)\\
    &=\frac{\sqrt{3}}{18}R_x\|\mathbf{v}\|_2
        (\mathbf{v}^\top\hat\Sigma\mathbf{v})\\
    &\leq\frac{\sqrt{3}}{18}R_x\lambda_{\max}(\hat\Sigma)\|\mathbf{v}\|_2^3.
\end{aligned}
\]
Thus we may take $M_3=(\sqrt{3}/18)R_x\lambda_{\max}(\hat\Sigma)$.
Substituting into the bound of Thm.~\ref{thm:third_derivative_bounds} gives
\[
\begin{aligned}
\delta_1(\epsilon)
&\leq \frac{1}{6} \left( \frac{\sqrt{3}}{18} R_x \lambda_{\max}(\hat\Sigma) \right)
    \sqrt{\Lcal(\w^*)} \left( \frac{2\epsilon}{\lambda_{\min}(\Hmat)} \right)^{3/2} \\
&= \frac{\sqrt{3}}{108} R_x \lambda_{\max}(\hat\Sigma)
    \sqrt{\Lcal(\w^*)} \left( \frac{2\epsilon}{\lambda_{\min}(\Hmat)} \right)^{3/2}.
\end{aligned}
\]
The right-hand side is $\bar\delta_1(\epsilon)$. The logistic loss is convex,
so its Rashomon set is connected, and $\lambda>0$ makes the Hessian positive
definite. Applying Thm.~\ref{thm:third_derivative_bounds} with this $M_3$ and
$\bar\eta=\bar\delta_1(\epsilon)/\epsilon$ gives the stated inclusions.
\end{proof}

\newcommand{\PropositionGlobalLogisticEnclosure}{%
Consider $\ell_2$-regularized logistic regression with $\lambda>0$, with $\Hmat=\nabla^2\Lcal(\wstar)$ and
\[
\begin{aligned}
\Hmat_{\max}&:=\tfrac14\hat\Sigma+\lambda\I,
&\kappa^2&:=\max_{1\leq i\leq n}\x_i^\top\Hmat^{-1}\x_i,\\
\theta&:=\frac{\lambda}{\lambda_{\max}(\Hmat)},
&\tau&:=\lambda_{\max}\!\bigl(\Hmat^{-1/2}\Hmat_{\max}\Hmat^{-1/2}\bigr).
\end{aligned}
\]
Here $\tau\geq1$, $0<\theta\leq1$, and $\kappa\geq0$. For $q\geq0$, let $a=\kappa\sqrt q$ and define
\[
\begin{aligned}
F_-(q)&:=q\int_0^1(1-t)\bigl[\theta+(1-\theta)e^{-at}\bigr]\,dt,\\
F_+(q)&:=q\int_0^1(1-t)\min\bigl\{\theta+(1-\theta)e^{at},\,\tau\bigr\}\,dt.
\end{aligned}
\]
Let $q_{\rm in}$ and $q_{\rm out}$ be the unique nonnegative solutions to
$F_+(q_{\rm in})=\epsilon\Lcal(\wstar)$ and $F_-(q_{\rm out})=\epsilon\Lcal(\wstar)$,
respectively. Then, for every $\epsilon>0$,
\[
\Rhat_{\epsilon_{\rm in}^{\rm C}}\subseteq\Rcal_\epsilon\subseteq\Rhat_{\epsilon_{\rm out}^{\rm C}},
\qquad
\epsilon_{\rm in}^{\rm C}:=\frac{q_{\rm in}}{2\Lcal(\wstar)},\quad
\epsilon_{\rm out}^{\rm C}:=\frac{q_{\rm out}}{2\Lcal(\wstar)}.
\]
Moreover $\epsilon_{\rm in}^{\rm C}\geq\epsilon/\tau$, and consequently the interior precision satisfies
\[
\frac{\operatorname{Vol}\bigl(\Rhat_\epsilon\cap\Rcal_\epsilon\bigr)}
     {\operatorname{Vol}\bigl(\Rhat_\epsilon\bigr)}
\;\geq\;\left(\frac{\epsilon_{\rm in}^{\rm C}}{\epsilon}\right)^{m/2}\;\geq\;\tau^{-m/2}.
\]
}

\paragraph{Validating the bound on synthetic data.}
We evaluate this Taylor bound for ridge logistic regression with $n=500$, $p=10$, $\lambda=0.01$, and no intercept. In each of 20 trials, we draw independent features uniformly from $[-\sqrt3,\sqrt3]$, so that each has unit variance, and correlate them to have pairwise correlation $\rho_X$. We draw a Gaussian coefficient vector and scale it to length $3$, then sample labels from the logistic model. Within each trial, we reuse the underlying draws across correlation values. We evaluate nine correlations from $0$ to $0.99$ and five loss tolerances from $0.0001$ to $0.1$.

The precision $P=\operatorname{Vol}(\Rhat_\epsilon\cap\Rcal_\epsilon)/\operatorname{Vol}(\Rhat_\epsilon)$ of the Hessian ellipsoid is the fraction of its volume inside the exact Rashomon set, as in \citet[\S5.1]{zhong2023sparse_gams}. Following the sampling algorithm in their App.~B, we estimate this for each fit and tolerance by sampling $N=50{,}000$ points uniformly from $\Rhat_\epsilon$ and measuring the fraction of samples with $\Lcal(\w)\leq(1+\epsilon)\Lcal(\wstar)$.

\begin{figure}[H]
\centering
\includegraphics[width=\linewidth]{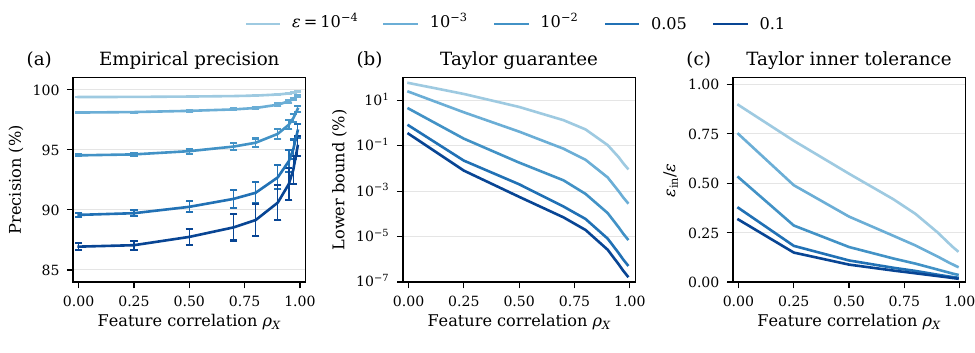}
\caption{\textbf{Empirical precision and the Taylor bound for ridge logistic regression across feature correlations and loss tolerances, averaged over 20 trials.}
\textbf{(a)}~Empirical precision with pointwise 95\% Student-$t$ confidence intervals.
\textbf{(b)}~Precision guaranteed by the Taylor bound of Cor.~\ref{cor:logistic_third_derivative_bounds}, $(\epsilon_{\rm in}/\epsilon)^{m/2}$, on a logarithmic scale.
\textbf{(c)}~Inner tolerance ratio $\epsilon_{\rm in}/\epsilon$; values closer to $1$ give a tighter bound.
The outer bound is available in only 3 of the 45 settings and is not plotted.
Colors indicate the loss tolerance $\epsilon$.%
}
\label{fig:ellipsoid-taylor-validation}
\end{figure}

{Fig.~\ref{fig:ellipsoid-taylor-validation} shows that the Hessian ellipsoid is a close proxy for the exact Rashomon set: empirical precision is at least $86.9\%$ in every setting and rises with feature correlation. The Taylor guarantee is conservative. It approaches zero as feature correlation rises, because the smallest Hessian eigenvalue shrinks, and it weakens as the tolerance grows; the outer bound is available in only 3 of the 45 settings. For example, at $\rho_X=0$, increasing $\epsilon$ from $0.0001$ to $0.1$ lowers the guaranteed precision from $57.80\%$ to $0.34\%$, while empirical precision only falls from $99.38\%$ to $86.94\%$.}

\clearpage

\end{document}